\documentclass[11pt,a4paper]{article}

\usepackage[margin=25mm]{geometry}
\usepackage[T1]{fontenc}
\usepackage{lmodern,amsmath,amssymb,booktabs,graphicx,xcolor}
\usepackage[hidelinks]{hyperref}

\definecolor{ink}{HTML}{183750}
\definecolor{sea}{HTML}{006C70}

\title{Copulas for Explainable AI}
\author{
  \textbf{Vahidin Jeleskovic}\thanks{
    Affiliation: Independent Researcher, Berlin, Germany.
    Email: \href{mailto:vahidin.jeleskovic@gmail.com}{\texttt{vahidin.jeleskovic@gmail.com}}.
    \emph{Disclaimer:} This work was conducted and written solely in the author's private capacity and personal responsibility as an independent researcher. The views, concepts, and methodologies expressed herein are exclusively those of the author and do not reflect the official policy, position, or opinion of, nor are they affiliated with, endorsed by, or the responsibility of, the author's current employer or any associated institution.
  }
}
\date{}
\hypersetup{pdfauthor={Vahidin Jeleskovic},pdftitle={Copulas for Explainable AI: From Scenario-Specific Sensitivity to Distribution-Based Explainability},pdfsubject={Global explainability of predictive models using copulas and scenario analysis},pdfkeywords={Explainable AI, copulas, surrogate models, scenario analysis, hypothesis testing, interpolation}}

\makeatletter
\renewcommand{\@maketitle}{%
  \begin{center}
  {\LARGE\bfseries\color{ink} \@title\\[5pt]}
  {\large From Scenario-Specific Sensitivity to Distribution-Based Explainability}\par\medskip
  {\normalsize\@author}
  \end{center}%
}
\makeatother

\begin{document}
\maketitle

\begin{abstract}

Understanding how simultaneous changes in dependent input variables affect the behaviour of artificial intelligence systems remains a central challenge in explainable artificial intelligence (XAI).

This paper proposes a model-agnostic framework for global explainability based on a copula representation of the joint input--output distribution of a frozen predictive model. Once estimated from archived input--output observations, this representation supports repeated scenario-specific explanation queries without requiring additional evaluations of the original model, subject to adequate statistical coverage and regularity conditions.

The framework enables the analysis of isolated and simultaneous input variations, their effects on output distributions, and the resulting changes in individual decisions. We demonstrate theoretically that reduced input--output distributions and conventional sensitivity indices may contain insufficient information to identify scenario-specific decision changes.

Furthermore, we establish conditions for statistically reliable interpolation and derive a conservative hypothesis test for decision-switching probabilities under valid approximation bounds. The framework requires no knowledge of the internal architecture of the underlying predictive model and accommodates alternative estimation techniques for the joint distribution.

A synthetic example involving income and work experience illustrates the proposed methodology and its practical implementation using a rank-based checkerboard estimator.

\end{abstract}

\begingroup
\fontsize{9.5}{11.5}\selectfont
\par
\smallskip
\noindent\textbf{JEL classification}\enspace C12, C14, C52\hfill
\par
\endgroup

\section{Introduction}
Suppose an analyst has a record of applicants' incomes, work experience and model scores. One question is how the share above a threshold would vary in a population with a higher mean income. Another is which of the same applicants would cross that threshold after a ten percent income change, with and without a specified change in experience. The first question can often be answered by changing the weights of recorded profiles. The second may require scores at previously unseen combinations of income and experience.

Let $X=(X_1,\ldots,X_m)^\top$ and let $W=f(X)$ denote the output of a frozen predictor including preprocessing. Our first object of estimation is the joint probability law
\[
 P_{X,W}(dx,dw)=P_0(dx)\,\delta_{f(x)}(dw).
\]
Here $P_0$ is the reference input law and $\delta_z$ assigns unit mass to $z$. We fit a reusable approximation to archived pairs $(X_i,W_i)$. A user then supplies a scenario $T_s(x)=x+\Delta x^{(s)}$ and a summary of interest. For example, the change in the score for one case is $f(T_s(x))-f(x)$. Reuse replaces both evaluations with a common estimate on a declared validity domain. The analyst may specify any feasible scenario within this domain. A paired comparison tracks the same cases across two selected scenarios.

\newpage
\subsection{From portfolio dependence to input--output modelling}
\begin{figure}[htbp]
\centering
\includegraphics[width=.56\linewidth]{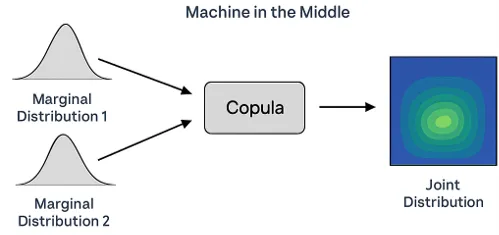}
\caption{The copula construction in two dimensions. In the fitted joint law the coordinates comprise the $m$ inputs and their recorded model score.}
\label{fig:machine}
\end{figure}

The application of copulas in portfolio analysis provides the conceptual foundation for the global explainable AI (XAI) framework developed in this paper. The underlying principle is the separation of marginal distributions from their dependence structure, which allows the joint distribution of multiple variables to be modelled flexibly \cite{Patton2004}. Figure~\ref{fig:machine} illustrates this principle.

For ease of exposition, consider two marginal distributions representing, for instance, the returns of two assets constituting a portfolio. According to Sklar's theorem \cite{Sklar1959,Nelsen2006}, their joint distribution can be represented through their marginal distributions and an appropriate copula. Estimating these components provides an approximation to the underlying joint distribution, from which the distribution of portfolio returns can be derived for a given allocation of assets. The extension to more than two input factors is well established in both theory and practice.

By analogy, the same principle can be applied to multiple input variables of an AI system. The proposed framework extends the copula representation to the joint distribution of the inputs and the observed model output. This statistical representation provides the basis for investigating how individual and simultaneous changes in the inputs affect the distribution of model outputs across a reference population.

The dependence structure of the inputs is treated as exogenous to the AI system over the period under consideration. The linearity assumption is confined exclusively to the construction of simultaneous input scenarios. For this purpose, the estimated input correlation matrix is held fixed and serves as a basis for determining the accompanying changes in the remaining input variables.

The copula-based representation of the joint input--output distribution accommodates both linear and nonlinear dependence structures, including asymmetric dependence and tail dependence, depending on the chosen copula specification. Consequently, no linearity assumption is imposed on the relationship between the inputs and the outputs of the AI system.

This separation allows for a computationally tractable construction of simultaneous input scenarios while preserving the flexibility required to capture complex nonlinear relationships in the statistical representation of the AI system's behaviour.

Throughout the analysis, the underlying AI model is treated as a given, frozen system. Its internal architecture, parameters and computational mechanisms remain unchanged. The proposed approach therefore requires neither explicit knowledge of these internal mechanisms nor any modification of the original model.

\newpage
\subsection{Related work and the question each method answers}
\paragraph{Population reweighting.}
Bachoc et al.~\cite{Bachoc2023} address the closest population-level question. They form the empirical joint law $Q_n$ of complete records including predictions and, when available, outcomes. For statistics $\phi$ and targets $t$, they seek
\[
 Q_t=\arg\min_{Q:\,\mathbb E_Q\phi=t}D_{\rm KL}(Q\Vert Q_n).
\]
For example, the target may be a higher mean income. Under their feasibility and rank conditions the solution exists, is unique and assigns exponential weights to the observed records. They also establish a Wasserstein convergence rate under additional conditions including bounded support and regularity of $\phi$.

Their empirical projection preserves observed combinations. This is valuable when recombining features would produce implausible profiles. One set of weights can answer multiple questions under the same constraints, without additional predictor calls. Changing the constraints generally requires a new projection. The weights alone supply no score for a particular applicant at a new combination of income and experience. Interpolation addresses that question at the cost of approximation error and stronger assumptions about local support.

\paragraph{Dependent stresses.}
Pesenti, Millossovich and Tsanakas \cite{Pesenti2021} propagate a stress through an inverse Rosenblatt representation. Their cascade sensitivity differentiates a risk functional of the output and separates the contribution of the target from those through dependent inputs. Some representations use a single Monte Carlo sample. The derivative is local in stress size and can summarize an entire population. Later work handles discontinuities and discrete factors \cite{Pesenti2025}. These measures suit factor prioritization. A cascade derivative alone leaves open which cases change decisions under a finite stress, even in the smooth example of Section~\ref{sec:cascade}.

\paragraph{Probability models for sensitivity analysis.}
Hu and Mahadevan \cite{Hu2019} fit a joint law of the selected inputs $X_S$ and output $W$ to estimate Sobol' indices. The dimension is $|S|+1$ for such a fit, just two for a first-order index. They also consider groups and dependent inputs. A small subset can make estimation practical when $m$ is large. Gamboa et al.~\cite{Gamboa2016} develop tests and confidence intervals for Sobol' indices. Our test concerns a different quantity, the probability of a decision change for the same case under two finite scenarios. Section~\ref{sec:reduced} shows why even all proper subset laws taken together can leave this probability undetermined.

Bastani et al.~\cite{Bastani2017} extract reusable decision trees to mimic a predictor. Sch\"arer and Trutschnig \cite{Scharer2026} study conditional laws and regression via empirical copula approximations. We use a joint fit to represent both reference frequencies and local scores.

\newpage
\subsection{From a fitted law to explanations}
A fitted distribution is useful only after specifying what to hold fixed. A change of population weights, an isolated input change and a joint input change answer different questions. Our scenario fixes a common starting record. We compare the baseline score, the score after changing only the target and the score after changing permitted companion inputs as well. Table~\ref{tab:aims} lists four queries for any pair of these conditions.

\begin{table}[htbp]
\centering\small
\caption{Four questions about the same eligible cases.}\label{tab:aims}
\medskip
\begin{tabular}{@{}p{.28\linewidth}p{.38\linewidth}p{.28\linewidth}@{}}
\toprule
Question & Population quantity & Evidence used \\
\midrule
Does the distribution shift? & Largest absolute gap between score distribution functions & Two score distributions\\[4pt]
How far do scores move? & Mean absolute score difference & Paired scores\\[4pt]
Which direction prevails? & Upward minus downward crossing probability & Signed crossing counts\\[4pt]
How many cases switch? & Probability of crossing in either direction & Switch count and sample size\\
\bottomrule
\end{tabular}
\end{table}

\paragraph{Other explanation tasks.}
LIME approximates a prediction locally \cite{Ribeiro2016}. SHAP allocates contributions relative to a reference value \cite{Lundberg2017}, with variants for dependent or grouped features \cite{Aas2021,Jullum2021}. Such allocations need not predict how often decisions change under a chosen joint movement. FlipTest \cite{Black2020} compares decisions across groups connected by optimal transport. Our pairs follow a declared change from the same reference case. Quantile perturbations that preserve an input copula \cite{IlIdrissi2024} offer another way to define the movement.

\paragraph{Contribution and scope.}
We make three contributions. First, we combine a reusable $(m+1)$-dimensional input--score law with explicit rules for pairing profiles and checking local coverage. One fit supports several changes at input combinations absent from the archive, subject to those checks. Each new query must pass the checks at every endpoint.

Second, we distinguish two sources of information loss. Marginal scenario distributions omit the pairing between scores. Reduced input--score distributions can omit the interaction that determines a response even when the pairing rule is known. We construct examples of both failures.

Third, we show how approximation error affects paired comparisons. When justified score bounds are available, counting only certain switches yields a conservative test about the frozen predictor. Without such bounds, we distinguish evidence about the fitted approximation from evidence obtained by directly auditing the predictor.

\paragraph{Model access.}
The framework is model-agnostic for systems satisfying A1--A7 and the relevant interpolation conditions. We need archived or newly collected scores to fit and check the representation. Once the representation is frozen, supported descriptive queries need no further calls to the original model. Direct calls remain useful for validation and for the reference calculation when access is available. The framework requires neither internal gradients nor observed outcomes to explain a model score.

Sections~\ref{sec:scope} and \ref{sec:method} define the validity conditions and the procedure. Section~\ref{sec:example} illustrates reuse and compares it with direct scoring. Section~\ref{sec:discussion} discusses limitations and extensions.

\clearpage
\section{Model assumptions, scope and input exclusion}
\label{sec:scope}
A1--A7 describe the comparison. Section~\ref{sec:reg} adds conditions for learning from an archive. Direct access to the frozen predictor bypasses the interpolation step.

\subsection{Reference population and measurement scales}
\paragraph{A1. Reference law.}
Let $X\sim P_0$ on a feasible set $\mathcal X\subseteq\mathbb R^m$. For continuous marginal distribution functions $F_j$, the joint distribution function has the representation
\begin{equation}\label{eq:sklar}
 F_X(x)=C_0\{F_1(x_1),\ldots,F_m(x_m)\}.
\end{equation}
Continuity makes $C_0$ unique \cite{Sklar1959,Nelsen2006}. Calculations based on a joint density additionally require absolutely continuous margins and an absolutely continuous copula. A deterministic relation among continuous predictors can violate the latter condition. For instance, if total income is the sum of two recorded components, we vary the components and recompute the total. Treating all three as freely varying coordinates would admit impossible records.

The model must capture dependence in the region under study. For a lower-tail shift, we can check joint tail frequencies and conditional quantile coverage on held-out data. Sensitivity to plausible alternative copulas limits the scope of any conclusion.

\paragraph{A2. Measurement resolution.}
We treat a numerical input such as income rounded to the nearest hundred as \emph{quasi-continuous} only if rounding has little effect on the target contrast. We compare the recorded scale with plausible continuous values within each rounding interval. If the change exceeds a prespecified tolerance in response units or alters the decision, we retain the discrete scale or withhold the conclusion. A change smaller than the recording unit requires an explicit model of unobserved values.

Ordinal grades require ordered transitions and probability masses. Discrete pair-copula constructions provide one extension \cite{Panagiotelis2012}. With jumps in the margins, the copula is generally identified only on the product of their ranges. For nominal variables, a scenario must name the categories involved. A mixed-data model can represent their dependence without imposing an arbitrary order \cite{Feldman2024}. Both extensions lie outside the continuous analysis below.

\subsection{Admissible variations and the pairing rule}
\paragraph{A3. Scope of the change.}
Partition the coordinates into targets $A$, fixed inputs $B$ and accompanying inputs $J$. The sets are disjoint, $A$ is nonempty and their union is $\{1,\ldots,m\}$. A measurable rule $T_s$ and optional auxiliary randomness $\xi$ independent of $X$ define
\begin{equation}\label{eq:scenario}
 X^{(s)}=T_s(X,\xi),\qquad X_B^{(s)}=X_B,\qquad
 \Delta X^{(s)}=X^{(s)}-X.
\end{equation}
Specify the target change, units and eligible population in advance. All configurations, including intermediate steps, must be feasible. If eligibility is restricted, report the eligible fraction and condition both sides on the same group. For example, a comparison near the finite maximum $h^\star$ of a score $h$ can condition on $h(X)\ge h^\star-\kappa$ for a fixed tolerance $\kappa>0$. This requires positive reference probability and yields a regional explanation.

An \emph{isolated} variation fixes every coordinate outside $A$. A \emph{joint} variation allows $X_J$ to follow a stated rule using the original record and the target change. For $A=\{1,\ldots,m\}$ there is no remainder to generate. The copula constrains plausible combinations but leaves the choice of movement to the analyst. In particular, preserving conditional ranks need not preserve the original joint distribution.

\newpage
\paragraph{A4. Pairing.}
Let $P_s$ denote the law of $X^{(s)}$ and $\pi_s$ the joint law of $(X,X^{(s)})$. For a scalar score $f=f_{\hat\theta}$ integrable under $P_0$ and $P_s$, define
\begin{equation}\label{eq:paired}
 \mu_s=\mathbb E_{P_s}f-\mathbb E_{P_0}f,\qquad
 M_s=\mathbb E_{\pi_s}\big|f(X^{(s)})-f(X)\big|.
\end{equation}
The populations determine $\mu_s$. The pairing also matters for $M_s$. We require the original record to be returned almost surely at zero change. One possible rule preserves successive conditional ranks of $X_J$ in a declared order \cite{Rosenblatt1952}, assuming continuous, strictly increasing conditional distributions.

\paragraph{A diagnostic example.}
Take independent $X_1,X_2\sim U(0,1)$ and $f(x)=x_2$. Target $X_1$ with a zero change. Keeping $X_2$ yields $M_s=0$. Redrawing $X_2'$ independently from its correct conditional law yields $\mathbb E|X_2'-X_2|=2\int_0^1\int_0^v(v-u)\,du\,dv=1/3$. Both rules give $P_s=P_0$ and $\mu_s=0$. The redraw would create a spurious response to an unchanged target.

\subsection{What can be identified under each scenario?}
\paragraph{A5. A fixed rule and an observable score.}
All archived pairs must use the same preprocessing, model version, input definition and score scale. Logs of class labels alone cannot recover a continuous score. For an integrable deterministic score and complete inputs the conditional law is
\begin{equation}\label{eq:graph}
 P(W\in dw\mid X=x)=\delta_{f(x)}(dw)\quad P_0\text{-almost everywhere}.
\end{equation}
The joint law is concentrated on a graph. Even continuous margins need not give an ordinary joint density. If only some inputs are conditioned on, remaining inputs can generate genuine variation. With all inputs fixed, a fitted conditional spread may reflect pooling, smoothing, finite resolution or misspecification. Its width alone measures neither intrinsic model randomness nor calibrated uncertainty in the estimated score.

\paragraph{A6. Coverage, overlap and sampling.}
The archive must represent the intended reference regime or admit a justified adjustment. Require independent cases for the sampling guarantees below. Use separate data for fitting, selecting admissible regions and evaluating performance. Fix the model, scenario and eligibility rule before the final evaluation. Multiple endpoints of one case remain paired.

Identifying a population response from \eqref{eq:graph} alone requires the endpoint law to give zero mass to reference-null sets, for example $P_s\ll P_0$. An exact point query in a continuous population needs additional structure. Section~\ref{sec:reg} gives a sufficient continuity condition. Supervised refitting further requires outcomes and a transport assumption, such as an unchanged conditional outcome law with overlap \cite{Sugiyama2007}.

\paragraph{A7. Single-period no-feedback assumption.}
Define the boundary around the step being explained. Its inputs are fixed before it produces a score. They may depend on one another and may come from other components of the same system. Within this step the score cannot change its own inputs, the scenario rule or the fitted parameters. The core comparison fixes preprocessing and a deterministic scalar scoring rule. When comparing configurations or fitted models, fix each rule in advance and use comparable output scales. This timing condition implies neither econometric exogeneity nor causal identification. Analysis of feedback over time requires an extension. Refitting is a separate comparison across populations.

\newpage
\subsection{When are there enough observations?}\label{sec:reg}
For reuse, specify a domain on which explanations are sought and the error one can tolerate. The following conditions give a sufficient route for the estimator in Section~\ref{sec:estimate}. They are stronger than the requirements for evaluating $f$ directly.

\paragraph{R1. Local coverage.}
Choose a metric in meaningful units, including any rescaling. In a region $D$ of the support assume, for some $a>0$, $d>0$ and all sufficiently small $r>0$,
\begin{equation}\label{eq:mass}
 \inf_{x\in D}P_0\{X\in B(x,r)\}\ge a r^d .
\end{equation}
This lower bound on local probability permits boundary points if their neighborhoods retain enough mass. For a fixed $x$, $N$ independent records yield an expected local count of at least $Nar^d$. For $J_0$ fixed query points with this property, the probability of at least one empty neighborhood is at most $J_0\exp(-Nar^d)$ by a union bound. Thus $N\ge \log(J_0/\delta)/(ar^d)$ suffices for nonempty neighborhoods with probability at least $1-\delta$. This controls coverage alone. Marginal ranges alone cannot detect holes in joint support.

\paragraph{R2. Local variation of the score.}
Assume that for all feasible pairs in each relevant neighborhood
\begin{equation}\label{eq:holder}
 |f(x)-f(z)|\le H\|x-z\|^\beta,\qquad 0<\beta\le1 .
\end{equation}
Continuity on the support identifies a unique continuous version of $f$ there. Two versions differing at a support point would differ throughout a neighborhood of positive mass. With a defensible $H$, a radius $r\le(\epsilon/H)^{1/\beta}$ limits the error of a local average to $\epsilon$. A discontinuous rule requires separate treatment near jumps. A local count cannot resolve an unknown decision boundary.

\paragraph{Model-agnostic interpretation of regularity.}

The regularity condition in \eqref{eq:holder} concerns the observable input--output relationship of the frozen predictor. It requires no knowledge of the internal architecture, model parameters, training procedure or computational mechanisms of the underlying AI system.

The quantities $H$ and $\beta$ are regularity parameters characterizing the local variation of the underlying input--output surface over the relevant domain. In particular, the framework does not require knowledge of the exact global Lipschitz constant of a neural network or its derivation from architectural properties.

The descriptive implementation of the proposed framework does not require numerical knowledge of these parameters. Their explicit specification becomes necessary when invoking the corresponding deterministic approximation bounds and the statistical guarantees derived from them. In the absence of defensible bounds, the analysis remains descriptive unless an alternative validation procedure provides the required guarantees.

\newpage
\paragraph{R3. Local resolution and independent checks.}
Prespecify minimum fit and validation counts per neighborhood, maximum diameter, a validation metric and a tolerance. For a sequence of partitions, require shrinking diameters and increasing counts over the retained region. Equation~\eqref{eq:mass} alone does not ensure this for a fitted partition. Check occupancy and report the fraction excluded. A small validation error averaged across a cell does not establish a pointwise guarantee. Where decisions matter, check agreement near the threshold and audit the switch indicators on separate paired cases.

\paragraph{Planning validation counts.}
For scores in $[0,1]$, fix $B_0$ candidate cells and the fitted rule before independent validation. Let $\bar e_B$ be the average absolute score error among $v_B>0$ validation cases in cell $B$. Conditional on cell counts, Hoeffding's inequality and a union bound \cite{Hoeffding1963} give, simultaneously for these cells with probability at least $1-\delta$,
\[
 \mathbb E[|W-\widetilde f(X)|\mid X\in B]\le
 \bar e_B+\sqrt{\log(B_0/\delta)/(2v_B)} .
\]
Thus $v_B\ge\lceil\log(B_0/\delta)/(2a_v^2)\rceil$ suffices for an additive allowance $a_v>0$. This conservative calculation concerns cell averages under the validation law. It provides no guarantee at an exact point or under a different within-cell distribution.

\paragraph{R4. Scope of transfer.}
Require every endpoint of an accepted comparison to be feasible and covered. A new combination in such a region is an interpolation query. A point outside the supported region is excluded even if a fitted density is positive there. If a region is sparse or fails a check, report the reason for withholding the answer. Statements about a population beyond the retained cases require further assumptions about the omitted region.

\newpage
\subsection{When may an input be excluded?}
\label{sec:exclusion}
Feature relevance and selection \cite{Dai2022,Aich2025,Yan2025} involve distinct decisions. Table~\ref{tab:decisions} separates three of them.
\begin{table}[htbp]
\centering\small
\caption{Scope of input exclusion.}\label{tab:decisions}
\medskip
\begin{tabular}{@{}p{.215\linewidth}p{.345\linewidth}p{.38\linewidth}@{}}
\toprule
Decision & Reason & Permitted conclusion \\
\midrule
Withhold a test & Insufficient variation, poor overlap or unresolved measurement error & The response is undetermined for this population. \\[4pt]
Hold an input fixed & The scenario rules out changing it & The input can still condition the variation of other coordinates. \\[4pt]
Remove an input & The proposed reduction meets a prespecified validation criterion & The reduced rule is acceptable for the stated use and population. \\
\bottomrule
\end{tabular}
\end{table}

\paragraph{Screening the fitted rule.}
For input $j$, define two families of scenarios. In $\mathcal S_j^{\rm iso}$ only $X_j$ varies. In $\mathcal S_j^{\rm joint}$ the same target changes are accompanied by movements in other inputs under the specified pairing rule. Compare them on a common eligible population. For each nonempty, prespecified finite family, define
\begin{equation}\label{eq:screen}
 B_j^{r}=\max_{s\in\mathcal S_j^{r}}M_s,
 \qquad r\in\{\mathrm{iso},\mathrm{joint}\}.
\end{equation}
The maximum is over scenarios, whereas $M_s$ averages over records. A small value can therefore coexist with large individual responses. For each family, specify the acceptable average absolute change $\varepsilon_j^r>0$ in score units before examining responses. Following the logic of practical equivalence \cite{Lakens2017}, consider
\begin{equation}\label{eq:tol}
 H_0:B_j^r\geq\varepsilon_j^r
 \quad\text{versus}\quad H_1:B_j^r<\varepsilon_j^r .
\end{equation}
For claims about $f$, use direct scores or account for approximation error. Let $U_s$ be simultaneous upper confidence bounds for the $M_s$ with joint coverage of at least $1-\alpha$. Then $B_j^r\leq\max_s U_s$ on the same coverage event. We declare the response negligible for that family only if $\max_s U_s<\varepsilon_j^r$. Failure to reject a zero mean change cannot establish this claim.

If the score uses only experience, the isolated income response is zero. Its joint response can be large because experience also moves. Conversely, joint movements may offset a large isolated response. The two assessments must therefore be reported separately. If isolated changes are infeasible, the joint response alone cannot establish the separate role of $X_j$.

\paragraph{Validating removal.}
The screen describes the fitted rule. The predictive value of retaining a feature is a separate question \cite{Williamson2023}. For a candidate set $A$, fit a reduced rule $g_{-A}$ without those inputs. On independent observations from the intended deployment population $P_{\rm dep}$, compare it with the full rule using the same loss $d$.
\begin{equation}\label{eq:removal}
 R_A=\mathbb E_{P_{\rm dep}}\!\left[d(Y,g_{-A}(X_{-A}))-d(Y,f(X))\right].
\end{equation}
Accept the reduction for that criterion only if a valid one-sided $(1-\alpha)$ upper confidence bound for $R_A$ falls below a prespecified noninferiority margin $\eta>0$. Assess the entire set removed at once. Removing two interchangeable predictors can lose information even when either is dispensable alone. Without outcome data or a justified outcome model, the analysis ends at scenario sensitivity.

\clearpage
\section{Methodology}\label{sec:method}
\subsection{Estimate the input--output law once}\label{sec:estimate}
Write $\mathcal D_N=\{(X_i,W_i)\}_{i=1}^N$ for the archive. We estimate the law of the inputs and the frozen model's score using a conditional probability kernel,
\begin{equation}\label{eq:jointfit}
 \widehat P_{X,W}(dx,dw)=\widehat P_X(dx)\,\widehat K(dw\mid x),\qquad
 \widetilde f(x)=\int w\,\widehat K(dw\mid x).
\end{equation}
This representation allows a singular target. It separates the frequency of profiles from the approximation of the scoring rule. The conditional mean is the score approximation used for paired comparisons. Other summaries require their own accuracy assessment.

\paragraph{One implementable estimator.}
We use a rectangular checkerboard in rank coordinates, related to empirical copula regression \cite{Scharer2026}. For clarity assume no input ties and let $b$ divide $N$. Partition each sorted input into $b$ equal-count blocks, splitting halfway between the adjacent order statistics at each cut. The outside edges are the observed minimum and maximum. Fit the marginal quantile function by linear interpolation through those edges at ranks $0,1/b,\ldots,1$. Use half-open cells, including the final right edge.

For an input cell $B$, let $n_B$ be its count and $U_B$ the uniform law on its rectangle in input units. Put
\begin{equation}\label{eq:cell}
 \widehat P_X=\sum_{B:n_B>0}\frac{n_B}{N}U_B,\qquad
 \widehat K(dw\mid x)=\frac{1}{n_B}\sum_{i:X_i\in B}\delta_{W_i}(dw),\quad x\in B .
\end{equation}
Equivalently, choose a row uniformly. Draw each input rank independently within its block and the score rank within its own interval of width $1/N$. Break score ties in a fixed order. The resulting joint rank law is a copula because each univariate rank is uniform. Transform input ranks by the fitted quantiles and the score rank by the empirical score quantile. This gives \eqref{eq:cell}. With atoms the copula need not be unique. Store the observed pairs as well if local score bounds are required.

\paragraph{Dimensionality.}
With $b$ blocks per input, the $b^m$ cells contain $N/b^m$ observations on average. For $N=20{,}000$ and $b=20$, this average falls from 50 to 2.5 when a third input is added. Simplified vine copulas \cite{Aas2009,Nagler2016} can ease input density estimation under additional assumptions. Their convergence rates need not extend to the singular input--score law.

\paragraph{What can be reused?}
An analyst can estimate the share of high scores in a region $A$ by integrating $\widehat K((c,\infty)\mid x)$ over $\widehat P_X(dx\mid A)$. For a specific new profile, $\widetilde f(x)$ is the mean of nearby recorded scores. The estimated conditional distribution pools different profiles within a cell. It must not be interpreted as the distribution of repeated deterministic predictions at $x$.

The fit spreads mass within each occupied rectangle. It can therefore assign mass to infeasible combinations. Apply known constraints and the checks in Section~\ref{sec:reg} to every query. A zero-count cell supplies no conditional estimate. The estimated score is piecewise constant and can miss changes within one cell or create jumps at its edges.

\paragraph{Why interpolation needs structure.}
Suppose no archived row equals a queried $x_*$. Infinitely many rules agree on all recorded scores and differ at $x_*$. Even for smooth rules a function supported in a small ball around $x_*$ containing no recorded input can change the answer while preserving the data. A bound on variation limits how large that change can be. Under R2, every score in the cell of $x_*$ lies within $H\,\mathrm{diam}(B)^\beta$ of $f(x_*)$. As this diameter shrinks, the fitted conditional law converges weakly to the point mass at $f(x_*)$. A threshold exactly at that score still requires special care.

\newpage

\subsection{One target input and a joint change}\label{sec:path}
Write $a_i$ and $\sigma_i$ for the reference means and standard deviations, with $0<\sigma_i<\infty$. Put $S=\operatorname{diag}(\sigma_1,\ldots,\sigma_m)$ and $Z=S^{-1}(X-a)$. Let $R=(\rho_{ij})$ denote the Pearson correlation matrix of $X$. Estimate these quantities on design data and hold them fixed for evaluation. For target $j$, let $\delta_j(x)$ be a signed increment in standard deviation units. For an income increase of ten percent, $\delta_j(x)=0.1x_j/\sigma_j$ when $x_j$ denotes original income.

Let $e_j$ be the $j$th unit vector. The isolated and joint endpoints in the original input units are
\begin{equation}\label{eq:arrows}
 T_{j,I}(x)=x+Se_j\delta_j(x),\qquad
 T_{j,J}(x)=x+SP_jRe_j\delta_j(x).
\end{equation}
The diagonal entries of $P_j$ equal one for the target and permitted companions and zero otherwise. All off-diagonal entries vanish. Both endpoints move $x_j$ by exactly $\sigma_j\delta_j(x)$ because $\rho_{jj}=1$. A permitted companion moves by
\begin{equation}\label{eq:slope}
 \Delta x_i=\rho_{ij}\frac{\sigma_i}{\sigma_j}\Delta x_j.
\end{equation}
Indeed, minimizing $\mathbb E[(Z_i-bZ_j)^2]=1-2b\rho_{ij}+b^2$ gives $b=\rho_{ij}$. The step keeps each companion's residual from this separate linear projection fixed. This is a scenario choice. Observations across people cannot establish how an individual's experience would evolve after a pay rise.

With all companions permitted and constant steps, the columns of $R\operatorname{diag}(\delta_1,\ldots,\delta_m)$ give all standardized joint increments in one operation. Each column starts from the same observation. No inverse or repeated multiplication is required. A zero increment returns the original record. Zero correlation gives zero movement, so the rule can miss nonlinear dependence. $R$ describes levels across profiles. Estimating correlations of changes requires separate data or assumptions.

\subsection{Which endpoints enter the comparison?}\label{sec:eligible}
Evaluate all endpoints on the same reference scale, with $\mathcal F(x)=(F_1(x_1),\ldots,F_m(x_m))$. For scenario $s$ the arrow in copula coordinates is
\begin{equation}\label{eq:coparrow}
 u=\mathcal F(x),\qquad u_s=\mathcal F(T_s(x)),\qquad \Delta u_s=u_s-u .
\end{equation}
Nonlinear margins can change its direction. A straight line drawn between endpoints need not trace the image of the entire input path.

Before examining scores, specify feasibility constraints and a rule for assessing support under $C_0$. For instance, require the conditional percentile of experience given income to fall inside a declared interval at each endpoint. Let $E$ contain the original records for which every required endpoint is admissible. Report the fraction retained and reasons for exclusion. A rare but feasible tail can instead be the declared study population. If too few cases qualify, withhold inference. Clipping a step at the boundary would define a different scenario.

For more than two inputs, bivariate checks can miss combinations that violate a joint constraint. In a specified order, a fitted vine copula can supply successive conditional percentiles \cite{Aas2009}. Apply a common, prespecified acceptance rule to the vector of percentiles, check retention on separate design data and report the order. The filter defines the scope of inference. It gives no significance level for a chosen arrow.

\newpage
\subsection{From the input copula to the score distribution}\label{sec:push}
Let $W_s=f(T_s(X))$ denote the scalar score, with $T_0(x)=x$. We reserve $Y$ for the observed outcome needed for supervised refitting. Let $Q(u)=(F_1^{-1}(u_1),\ldots,F_m^{-1}(u_m))$ use marginal quantile functions. For deterministic rules, the score distribution on the eligible population is
\begin{equation}\label{eq:push}
 G_s(t)=\Pr(W_s\le t\mid X\in E)
 =\frac{\displaystyle\int_{(0,1)^m}\mathbf 1\{Q(u)\in E\}
          \mathbf 1\{f(T_s(Q(u)))\le t\}\,dC_0(u)}
        {\displaystyle\int_{(0,1)^m}\mathbf 1\{Q(u)\in E\}\,dC_0(u)} .
\end{equation}
For reuse, substitute the fitted input law and $\widetilde f$ from \eqref{eq:jointfit}. In particular, with $\widehat P_X(E)>0$ the joint scenario law for a baseline and two changes is estimated by
\[
 \int \delta_{\left(\widetilde f(x),\,\widetilde f(T_I(x)),\,\widetilde f(T_J(x))\right)}\,
        \widehat P_X(dx\mid E).
\]
The shared $x$ and the maps $T_I,T_J$ supply the pairing. Independent draws from three fitted conditional laws would create artificial variation at zero change.

For a fixed cohort, average the same quantities over its eligible records. Avoid double weighting by a fitted copula density \cite{Torre2019}. The separate scenario distributions leave the pairing unspecified. Changing the target population may require different integration weights. A change to the predictor, preprocessing or covered domain calls for renewed checks and possibly a new fit.

\subsection{Three comparisons for the same people}\label{sec:three}
For a prespecified endpoint pair $k=(a,b)$, take the second score minus the first. We abbreviate the isolated and joint endpoints by $I$ and $J$ when $j$ is clear. All expectations below condition on eligibility. Define
\begin{equation}\label{eq:targets4}
 D_k=W_b-W_a,\quad \mu_k=\mathbb E D_k,\quad M_k=\mathbb E|D_k|,
 \quad d_k=\sup_t |G_b(t)-G_a(t)|.
\end{equation}
\begin{center}\small
\begin{tabular}{@{}p{.18\linewidth}p{.72\linewidth}@{}}
\toprule
Pair & Question answered for target $j$ \\
\midrule
$(0,I)$ & How does the score respond to the target alone? \\
$(0,J)$ & How does it respond to the specified joint movement? \\
$(I,J)$ & What changes when companions move at the new target value? \\
\bottomrule
\end{tabular}
\end{center}
For each record, $D_{0,J}=D_{0,I}+D_{I,J}$. The same identity holds for signed means. Absolute changes and distributional distances generally do not add. The last contrast can include both companion main effects and interactions. An interaction alone would require a further comparison with a companion-only change at the original target value.

For example, if $f(x)=x_2$ and $j=1$, then $D_{0,I}=0$ but $D_{0,J}=\rho_{21}(\sigma_2/\sigma_1)\Delta x_1$ when the second input accompanies the first. A large joint response is compatible with a score that never reads the target. Reporting the two paths side by side identifies this ambiguity.

For threshold $c$, let $s_k(c)$ be the probability that exactly one score exceeds $c$. The interval between the two scores has length $|D_k|$. Integrating its indicator and taking expectations gives $M_k=\int_{\mathbb R}s_k(c)\,dc$. A tolerance for the average distance and a tolerance for switches at one operational threshold therefore serve different purposes.

\newpage
\subsection{What cascade sensitivities leave undetermined}\label{sec:cascade}
Fix the population throughout this comparison. For a common stress of size $h$ on input $j$, let $W_I(h)$ change only the target and let $W_J(h)$ use the inverse Rosenblatt construction of Pesenti et al.~\cite{Pesenti2021}, holding the auxiliary ranks fixed. Both start at $W_0$. For a law-invariant risk functional $\mathcal R$ in their class, write $S_j$ and $C_j$ for the respective derivatives of $\mathcal R(W_I(h))$ and $\mathcal R(W_J(h))$ at zero. Whenever these derivatives exist,
\begin{equation}\label{eq:local}
 \lim_{h\downarrow 0}\frac{\mathcal R(W_J(h))-\mathcal R(W_I(h))}{h}=C_j-S_j .
\end{equation}
This identity follows by subtracting the two difference quotients. It requires the same stress path and reference law. A linear projection can follow a different path, and reselecting the population at each step also changes the estimand.

\paragraph{The joint law across scenarios.}
For continuous score margins, let $C_{ab}^{W}$ be the copula of $(W_a,W_b)$ for the same eligible cases. At threshold $c$, put $u=G_a(c)$ and $v=G_b(c)$. Write $p_+=\Pr(W_a\le c<W_b)$ and $p_-=\Pr(W_b\le c<W_a)$. Each probability equals the corresponding marginal probability minus the joint probability of both scores being at or below $c$. Hence
\begin{equation}\label{eq:switch}
 p_+-p_-=u-v,\qquad s_k(c)=p_++p_-=u+v-2C_{ab}^{W}(u,v).
\end{equation}
The input copula $C_0$ describes profiles. The second copula describes how a case's two scores occur together. Paired observations estimate $s_k$ directly, even with ties. For discrete scores use the joint probability $\Pr(W_a\le c,W_b\le c)$ in place of the copula value.

\paragraph{Proposition 1.}
For a common Gaussian input law and a common stress rule, smooth predictors can have identical score distributions at every stress size, zero marginal and cascade sensitivities, and any switching probability in $[0,1]$ between $I$ and $J$ at a unit step and threshold $1/2$.

\paragraph{Proof.}
Let $X_1,Z,A,B$ be independent standard normals and $X_2=X_1+Z$. Use inputs $(X_1,X_2,A,B)$. Increase $X_1$ by $h$. In $I$ leave the other inputs fixed. In $J$ also increase $X_2$ by $h$, preserving its conditional rank because $Z$ is unchanged. This is both a Rosenblatt path and the population projection in \eqref{eq:slope}. For $0\le\omega\le\pi$, fix the predictor
\[
 f_\omega(x_1,x_2,a,b)=\Phi(a\cos t+b\sin t),\qquad t=x_1+\omega x_2 ,
\]
where $\Phi$ is the standard normal distribution function. Conditional on $X_1,X_2$, every projection of $(A,B)$ onto a unit vector is standard normal. Hence both scores are uniform on $(0,1)$ for every $h$. All such risk functionals remain constant. At $h=1$ the projection directions differ by $\omega$. The angle of $(A,B)$ is uniform on the circle. The scores lie on opposite sides of $1/2$ on two sectors of angle $\omega$, giving $s_{I,J}(1/2)=\omega/\pi$. \hfill$\square$

At $\omega=\pi$, $W_J=1-W_I$. Every decision reverses almost surely, half in each direction, and $M_{I,J}=1/2$. At $\omega=0$, both scores agree case by case. The net crossing probability is zero for every $\omega$.

\paragraph{Interpretation.}
For each $\omega$ we hold one predictor fixed across scenarios. The family of predictors shows why knowing all the marginal laws still leaves the switch rate undetermined. This result holds even when the projection and Rosenblatt paths agree. Paired evaluations retain the missing information. They explain sensitivity to a declared change without assigning causal credit to individual inputs.

\newpage
\subsection{What reduced input--output laws leave undetermined}\label{sec:reduced}
In the probability model approach of Hu and Mahadevan \cite{Hu2019}, a law of $(X_S,W)$ is useful for estimating $\mathrm{Var}(\mathbb E[W\mid X_S])$. For independent inputs and $0<\mathrm{Var}(W)<\infty$, dividing by $\mathrm{Var}(W)$ gives the closed Sobol' index of $S$. A paired scenario asks how the score changes while the same remaining coordinates follow a specified path. Integration over omitted coordinates can discard exactly this information.

\paragraph{Proposition 2. Insufficiency of reduced input--output laws.}
For each $m\ge2$, two smooth deterministic predictors can have the same input law, identical joint laws of $(X_S,W)$ for every proper subset $S\subsetneq\{1,\ldots,m\}$ and identical Sobol' indices of every order. Under the same feasible input change, their decision switch probabilities can be one and zero.

\paragraph{Proof.}
Let the $X_j$ be independent uniforms on $[0,1)$, and for $k=1,2$ set
\begin{equation}\label{eq:sine}
 f_k(x)=\tfrac12\left[1+\sin\!\left(2\pi\left(kx_1+\sum_{j=2}^m x_j\right)\right)\right],
 \qquad W_k=f_k(X).
\end{equation}
For a proper $S$, condition on all coordinates except one outside $S$. Its coefficient is a positive integer. Its phase modulo one is therefore uniform for either rule, whatever values the other coordinates take. Thus $W_k\mid X_S$ has the same distribution as $(1+\sin(2\pi U))/2$ for a uniform $U$, independently of $X_S$ and $k$. The full input--score laws differ because the two deterministic functions differ on a set of positive input probability.

Every proper subset has conditional mean $1/2$ and hence zero closed index. In the orthogonal variance decomposition all variance lies in the full interaction. Each first-order index is zero and each total-effect index is one for both models. Now use $T(x)=((x_1+1/2)\bmod 1,x_2,\ldots,x_m)$. The phases change by $\pi$ and $2\pi$ modulo $2\pi$, respectively. Consequently
\[
 f_1(T(x))=1-f_1(x),\qquad f_2(T(x))=f_2(x).
\]
At threshold $1/2$ ties have probability zero. Every decision reverses for the first rule almost surely and none reverses for the second. \hfill$\square$

\begin{center}\small
\begin{tabular}{@{}lcc@{}}
\toprule
Quantity for $m=2$ & $f_1$ & $f_2$\\
\midrule
First-order indices $(S_1,S_2)$ & $(0,0)$ & $(0,0)$\\
Total-effect indices $(S_{T_1},S_{T_2})$ & $(1,1)$ & $(1,1)$\\
Score after the shift & $1-W_1$ & $W_2$\\
Switch probability at $c=1/2$ & $100\%$ & $0\%$\\
\bottomrule
\end{tabular}
\end{center}

\paragraph{What the comparison establishes.}
For $m=2$, the two bivariate laws $(X_1,W)$ and $(X_2,W)$ therefore leave the switch probability unidentified. The same contrast holds for the ordinary increment $+1/2$ restricted to starting cases with $X_1<1/2$. The subset-law equality above refers to the original population. The cyclic shift provides a simple example with full overlap.

The result concerns the information retained by proper subset laws. Hu and Mahadevan's original data contain complete rows. Those rows can support a different analysis. A full law with the stated map identifies the paired response here because the shift preserves the input law. Estimating it accurately remains a separate problem. A sufficient lower-dimensional representation may work when additional structure is known.

\newpage
\subsection{How approximation error enters an explanation}\label{sec:bounds}
Compare $f$ and $\widetilde f$ on the same eligible cases. Assume a justified envelope $|f(z)-\widetilde f(z)|\le e(z)$ for each relevant endpoint. For \eqref{eq:cell}, R2 gives $e(z)=H\,\mathrm{diam}(B_z)^\beta$ when it applies throughout the cell. Shrinking diameters on supported cells then drive the score error to zero. A fixed grid generally retains bias as $N$ grows.

\paragraph{Proposition 3.}
For a pair $k=(a,b)$ write $e_s=e(T_s(X))$ and $\widetilde W_s=\widetilde f(T_s(X))$. Tildes below indicate substitution of the score only. Expectations use a common distribution of eligible cases. Then
\begin{align}
 |\widetilde M_k-M_k| &\le \mathbb E[e_a+e_b],\label{eq:transfer}\\
 |\widetilde s_k(c)-s_k(c)| &\le
 \Pr(\widetilde Z_k\ne Z_k)
 \le \sum_{s\in\{a,b\}}\Pr(|\widetilde W_s-c|\le e_s),\label{eq:ambig}
\end{align}
where $Z_k$ indicates a switch in either direction and $\widetilde Z_k$ uses the approximate scores. For $e_s\le e_*$ almost surely, the score distribution satisfies
\[
 \widetilde G_s(t-e_*)\le G_s(t)\le\widetilde G_s(t+e_*).
\]

\paragraph{Proof.}
Apply the reverse triangle inequality to the absolute score difference. A switch indicator can disagree only if at least one endpoint decision differs, which requires its estimated score to be within the error envelope of $c$. The distribution bounds follow by inclusion of the corresponding events. \hfill$\square$

Consequently a small score error may still alter many threshold decisions. As a sufficient stability condition, assume $\Pr(|W_s-c|\le r)\le A r^\gamma$ for small $r$ with $\gamma>0$. Then a uniform error $e_*$ bounds the switch disagreement by $2A e_*^\gamma$ for small $e_*$. An atom at the cut can defeat this argument.

\paragraph{Bounds for individual cases.}
If scores lie in $[0,1]$ and $H,\beta$ are defensible independently of the archive, intersect the restrictions from each observed neighbor of $z$ in cell $B_z$.
\begin{equation}\label{eq:envelope}
 [l(z),u(z)]=[0,1]\cap\bigcap_{i:X_i\in B_z}
 [W_i-H\|z-X_i\|^\beta,\, W_i+H\|z-X_i\|^\beta] .
\end{equation}
An empty intersection flags incompatible assumptions. A positive decision is certain under the envelope if $l(z)>c$, a negative one if $u(z)\le c$. Otherwise leave the decision unresolved. Count certain switches for a lower bound and add unresolved pairs for an upper bound. These deterministic bounds concern a specified set of cases. They are separate from confidence intervals.

\paragraph{A second source of error.}
For fixed maps and a common eligibility event $E$ of positive probability under both laws, put $P=P_0(\cdot\mid E)$ and $\widehat P=\widehat P_X(\cdot\mid E)$. Holding the fit fixed, add and subtract $\mathbb E_P\widetilde Z_k$ to obtain
\[
 \big|\mathbb E_{\widehat P}\widetilde Z_k-\mathbb E_P Z_k\big|
 \le \big|\mathbb E_{\widehat P}\widetilde Z_k-\mathbb E_P\widetilde Z_k\big|
     +P(\widetilde Z_k\ne Z_k).
\]
The first term measures the effect of replacing the input law. The second bounds the effect of replacing the score. Auditing scores on the same cases addresses only the second term. If the population itself is estimated, check how well the fitted law reproduces the relevant profile frequencies on independent data.

\newpage
\subsection{Inference for paired scores}\label{sec:infer}
The following tests target the rule evaluated on $n$ eligible i.i.d.\ cases. Plugging in $\widetilde f$ targets the fitted rule. Section~\ref{sec:cert} gives a separate test for $f$ using bounds. Fix $K$ comparisons, one threshold per pair and the design independently (A6--A7). Allocate $\alpha_F+\alpha_M+\alpha_T+\alpha_S\le\alpha$ to the four analyses in Table~\ref{tab:aims}.

\paragraph{Does the score distribution change?}
Test $H_{0k}^F:G_a(t)=G_b(t)$ for all $t$ against inequality at some $t$. Compute
\begin{equation}\label{eq:band}
 \widehat H_k(t)=\frac{1}{n}\sum_{\ell=1}^{n}
 \left[\mathbf 1\{W_{b\ell}\le t\}-\mathbf 1\{W_{a\ell}\le t\}\right],
 \qquad \widehat d_k=\sup_t|\widehat H_k(t)|.
\end{equation}
Process tied scores together. Wang et al.\ propose a paired bootstrap \cite{Wang2025}. We use a conservative bound allowing any within-pair dependence. Reject $H_{0k}^F$ when
\begin{equation}\label{eq:r}
 \widehat d_k>r_F,\qquad r_F=\sqrt{\frac{2}{n}\log\frac{4K}{\alpha_F}} .
\end{equation}
\emph{Justification.} The Dvoretzky--Kiefer--Wolfowitz inequality \cite{Massart1990} bounds the probability that a single empirical distribution function differs uniformly from its population counterpart by more than $r_F/2$ by $2\exp(-nr_F^2/2)$. A union bound over at most $2K$ margins and the triangle inequality give simultaneous bands $\widehat H_k(t)\pm r_F$ for $G_b(t)-G_a(t)$. Shared baselines are allowed. A radius of at least one is uninformative.

\paragraph{How large is the average absolute movement?}
For scores in a known interval of width $L$, compute $\widehat M_k=n^{-1}\sum_\ell |D_{k\ell}|$ and $\widehat\mu_k=n^{-1}\sum_\ell D_{k\ell}$. Hoeffding's inequality \cite{Hoeffding1963} and a union bound give simultaneous intervals for $M_k$,
\begin{equation}\label{eq:hoeff}
 [L_k,U_k]=[\widehat M_k-h,\widehat M_k+h]\cap[0,L],
 \quad h=L\sqrt{\frac{1}{2n}\log\frac{2K}{\alpha_M}} .
\end{equation}
For tolerance $\varepsilon_k$, report material movement if $L_k>\varepsilon_k$, negligible if $U_k<\varepsilon_k$, and unresolved otherwise. Without a known bound, withhold this interval.

\paragraph{Does one crossing direction prevail?}
At fixed $c$, count $N_+$ upward and $N_-$ downward crossings as in \eqref{eq:switch}. Put $d=N_++N_-$. Under $p_+=p_-$, conditional on $d$, $N_+\sim\mathrm{Binomial}(d,1/2)$. Use the exact two-sided McNemar test \cite{Fagerland2013}, doubling the smaller inclusive tail and capping at one. Set $p=1$ for $d=0$. Reject at $p\le\alpha_T/K$.

\paragraph{How often do decisions change?}
Test $H_0:s_k(c)\le\tau_k$ against $s_k(c)>\tau_k$ for a fixed tolerable fraction $\tau_k$. Each case supplies one switch indicator. Its sum $d$ is binomial under i.i.d.\ sampling, with the largest null upper tail at the boundary. Reject when
\begin{equation}\label{eq:binom}
 p_S=\Pr\{\mathrm{Binomial}(n,\tau_k)\ge d\}\le\alpha_S/K .
\end{equation}
Use all $n$ cases here. Conditioning on $d$ would remove the quantity of interest.

\paragraph{Error control.}
The union bound limits the probability of any false rejection or interval noncoverage to $\alpha$ in this fixed family. Retain unavailable pairs in $K$. Post hoc selection of thresholds, comparisons or repeated analyses requires a separate plan.

\newpage
\subsection{Testing the frozen predictor using bounded scores}\label{sec:cert}
Suppose the analyst wants to know whether allowing companion inputs to move changes decisions for more than a tolerable share $\tau$ of the eligible population. Fix the projection, cut $c$, admissible region and fitted representation independently of the evaluation cases. For the decision $A_s(x)=\mathbf 1\{f(T_s(x))>c\}$, test
\begin{equation}\label{eq:hcert}
 H_0:s_{I,J}(c)\le\tau\quad\text{against}\quad H_1:s_{I,J}(c)>\tau,
 \qquad s_{I,J}(c)=\Pr_{P_0}(A_I(X)\ne A_J(X)\mid E).
\end{equation}
The same construction applies to any prespecified endpoint pair. Sample $n$ independent eligible profiles from the target population. Assume valid lower and upper bounds $l_s,u_s$ on the actual frozen score at each endpoint, for instance from \eqref{eq:envelope} with a known smoothness bound. Define the indicator of a certain switch by
\begin{equation}\label{eq:certain}
 Z^-=\mathbf 1\{u_I\le c<l_J\ \text{or}\ u_J\le c<l_I\},
 \qquad d^-=\sum_{i=1}^{n}Z^-_i .
\end{equation}
Count all unresolved cases in the denominator. Selecting only easily classified profiles would change the target population.

\paragraph{Proposition 4. A conservative test for the original rule.}
Under these assumptions, the following upper tail is a valid one-sided $p$-value for \eqref{eq:hcert}.
\begin{equation}\label{eq:certtest}
 p_{\rm bound}=\Pr\{\mathrm{Binomial}(n,\tau)\ge d^-\}.
\end{equation}
For $K$ prespecified comparisons sharing a switching budget $\alpha_S$, reject each null when $p_{\rm bound}\le\alpha_S/K$. Allocate error across any other planned tests as well.

\paragraph{Proof.}
Conditional on the frozen design, each $Z^-_i$ is at most the true switch indicator. Thus $d^-\le d$, where the true count $d$ is binomial with parameters $n,s_{I,J}(c)$. The upper tail at $d^-$ is at least the tail at $d$. Under the null the latter is a valid $p$-value by stochastic monotonicity in the success probability. The union bound gives the stated multiplicity control. \hfill$\square$

\paragraph{What the test requires.}
Bounds may be conservative, so an inconclusive test can reflect low resolution. When an envelope has only a simultaneous coverage guarantee of $1-\eta$ over all tested endpoints, reserve $\eta$ from the overall error budget. The chance of a false rejection is bounded by the probability of any envelope failure plus the testing budget for the true counts. Marginal coverage at one endpoint is insufficient for this argument.

For example, the intervals $[0.40,0.48]$ and $[0.51,0.58]$ force a switch at $c=0.5$. Changing the second interval to $[0.49,0.58]$ makes the pair unresolved. Its contribution to $d^-$ becomes zero even if the fitted mean exceeds $0.5$ at the second endpoint. This protects the test against spurious switches at the cost of power.

An independent sample of starting inputs can be used without calling $f$ at the new endpoints. Drawing from $\widehat P_X$ instead changes the population. Increasing the number of such draws cannot validate a claim about $P_0$. Without a defensible envelope, use direct evaluations for inference about the original rule.

\newpage
\subsection{Implementation, audit and automation}\label{sec:implementation}
The two procedures separate the cost of constructing a representation from the cost of answering a question. The first stage needs archived model scores. The second can run in a separate environment with no access to the predictor.

\begin{center}
\begin{minipage}{.98\linewidth}
\small\hrule\smallskip
\textbf{Algorithm 1}\quad Fit and qualify a reusable joint law\par\smallskip\hrule\medskip
\begin{enumerate}\setlength{\itemsep}{2pt}\setlength{\topsep}{3pt}
\item Record the model and preprocessing versions. Separate fit, validation and final audit cases before estimating margins, the copula or movement parameters.
\item Estimate $\widehat P_{X,W}$ by \eqref{eq:jointfit}--\eqref{eq:cell}. Store cell edges, counts, scores and the reference scales and correlations. Record known constraints and any justified regularity bounds.
\item On validation cases, measure local error and occupancy. Mark cells failing the declared rules as unavailable. Freeze the representation, eligible domain and diagnostics.
\item Keep direct scores from the final audit separate. A model or domain change triggers reassessment of the stored fit.
\end{enumerate}
\hrule
\end{minipage}
\end{center}

\begin{center}
\begin{minipage}{.98\linewidth}
\small\hrule\smallskip
\textbf{Algorithm 2}\quad Answer a supported paired query without model calls\par\smallskip\hrule\medskip
\begin{enumerate}\setlength{\itemsep}{2pt}\setlength{\topsep}{3pt}
\item Specify the reference cohort or draw from $\widehat P_X$. Choose targets, changes, masks, comparisons and thresholds. Construct all endpoints for each starting record.
\item Enforce feasibility and common coverage. Report omissions by reason. Withhold the comparison if too few eligible cases remain.
\item Evaluate $\widetilde f$ on matched endpoints. Check the zero-step identity. Report the summaries in Table~\ref{tab:aims} and the bounds in \eqref{eq:envelope} when justified.
\item Label fitted-law summaries as descriptive. Use \eqref{eq:certtest} only with valid bounds and independent target cases. Record the query, fit identifier, retention and any failed checks.
\end{enumerate}
\hrule
\end{minipage}
\end{center}

\paragraph{Audit against the original model.}
For $J$ prespecified comparisons on independent eligible audit cases, let $\widehat q_j$ be the fraction of cases on which the switch indicators disagree. With probability at least $1-\eta$, each population disagreement probability satisfies
\begin{equation}\label{eq:audit}
 q_j\le\min\left\{1,\widehat q_j+\sqrt{\log(J/\eta)/(2n_j)}\right\}
\end{equation}
by the one-sided Hoeffding bound and a union bound \cite{Hoeffding1963}. Here $n_j$ counts independent audit cases. This controls the middle term of \eqref{eq:ambig} under that audit law. A new endpoint distribution requires separate justification. Small average error under baseline inputs can conceal large error after a shift.

\paragraph{Scope and cost.}
A direct comparison of $m$ targets at $q$ steps costs up to $n(1+2mq)$ predictor evaluations with a shared baseline. Reuse replaces these with lookups after fitting and validation. A separate direct audit may require calls. Automation can schedule repeated analyses, but searching over scenarios or monitoring multiple releases requires its own error control.

\clearpage
\section{Worked example with synthetic income and experience}\label{sec:example}
We illustrate the procedure using synthetic profiles. Income increases by five or ten percent. Experience stays fixed or follows a linear projection. The comparison describes model behavior under A7. It implies no causal effect of pay on experience.

\subsection{A reproducible synthetic population}
Draw $(U,V)$ with uniform margins and the Clayton copula \cite{Clayton1978,Nelsen2006} with parameter two,
\[
 C_0(u,v)=(u^{-2}+v^{-2}-1)^{-1/2}.
\]
Income in thousands is $X_1=20+60U$ and work experience in years is $X_2=40V$. A score above $0.5$ defines a positive decision. The frozen score is
\begin{equation}\label{eq:toy}
 f(x)=\left[1+\exp\{-8(u+v-1)\}\right]^{-1},\qquad
 u=(x_1-20)/60,\quad v=x_2/40 .
\end{equation}

\begin{figure}[htbp]
\centering
\includegraphics[width=.99\linewidth]{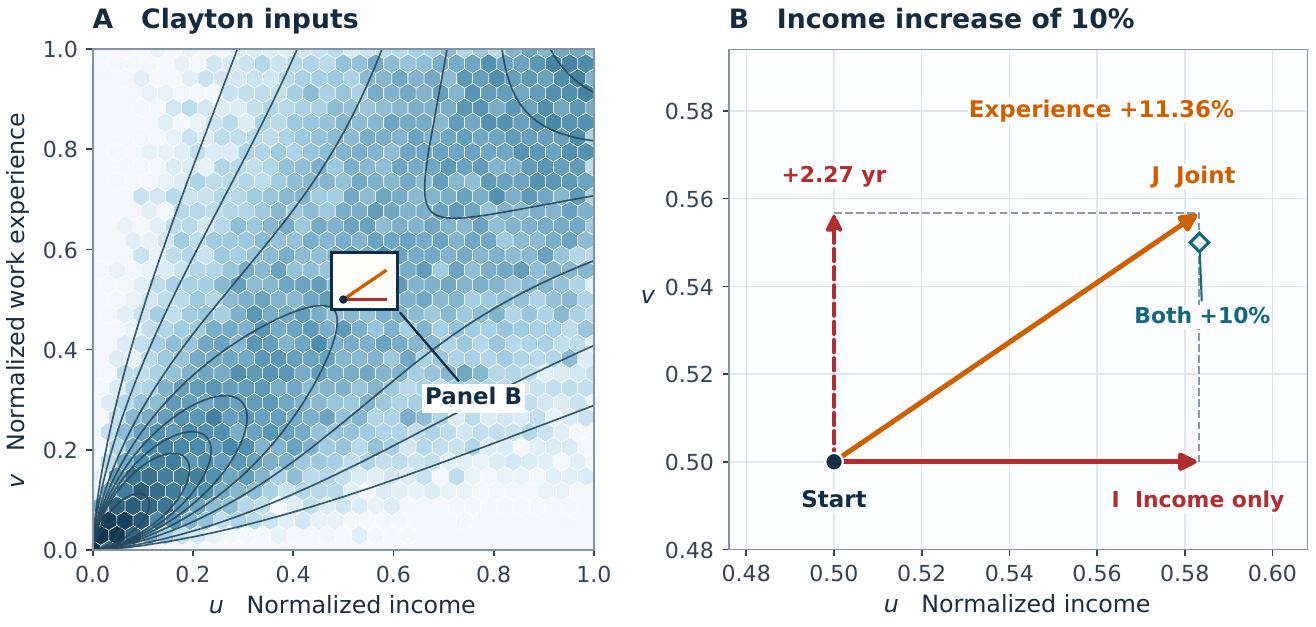}
\caption{A. Darker hexagons contain more of the 20,000 design profiles. Curves show Clayton density contours. B. Enlarged view at $(0.5,0.5)$. Red shows the isolated income change $I$ and the dashed vertical component of the projected move. Orange shows the joint change $J$. The diamond marks a separate $10\%$ increase in both inputs for comparison only.}
\label{fig:clayton}
\end{figure}

\paragraph{Reading the arrows.}
In Fig.~\ref{fig:clayton} the uniform margins give normalized CDF coordinates in $[0,1]$. The standardized variables in Section~\ref{sec:path} would instead be $Z_1=\sqrt{12}(u-1/2)$ and $Z_2=\sqrt{12}(v-1/2)$. We apply the percentage change to income in original units. From $(50,20)$, a $10\%$ increase gives $\Delta x_1=5$ and $\Delta u=5/60$. With the design estimate $\widehat\rho=0.68137$ and $\sigma_2/\sigma_1=40/60$, \eqref{eq:slope} gives
\[
 \Delta x_2=\widehat\rho(40/60)\,5=2.2712\ \text{years},\qquad
 \Delta v=\widehat\rho\,\Delta u=0.05678 .
\]
Thus $I=(0.58333,0.50000)$ and $J=(0.58333,0.55678)$. Experience rises by $11.36\%$ to $22.27$ years for this profile. A separate $10\%$ rise would give $22$ years and $v=0.55$. The proportional change in experience varies across profiles.

\newpage

\subsection{Two queries from a single stored fit}\label{sec:reuse}
Use the 20,000 design profiles and their scores to build \eqref{eq:cell} with $b=20$ blocks per input. The estimator does not use the Clayton parameter or the score formula. We evaluate cell widths in normalized $(u,v)$ coordinates using the maximum norm. On 10,000 independent validation pairs we measure each occupied cell's mean absolute score error. The illustrative rules require 20 fit cases, 10 validation cases, diameter at most $0.06$ and mean absolute validation error at most $0.05$. They retain 269 of 400 cells. The first failing check is the fit count in 116 cells and the validation count in 15. These are descriptive screens.

For comparison, taking $B_0=400$, $\delta=0.05$ and $a_v=0.05$ in Section~\ref{sec:reg} gives a sufficient count of 1,798 validation observations per cell. Even then the upper bound adds $0.05$ to the observed error. The ten-case screen supplies no such precision guarantee.

\paragraph{A point query.}
For income 50 and experience 20, $(u,v)=(0.5,0.5)$. The fitted cell has 61 fit and 36 validation cases. It gives $\widetilde f=0.5070$ and conditional mass $0.4098$ at or below $0.5$. The latter describes pooled scores. The actual score for this input is fixed. At $(0.05,0.95)$ the procedure withholds the answer because the joint cell is sparse. At $(1.05,0.5)$ it refuses extrapolation.

\paragraph{Two paired queries.}
With the archive frozen, draw 10,000 starting profiles from $\widehat P_X$. Check all five endpoints (baseline, isolated and joint at each step). Of the 2,535 exclusions, 1,523 first fail the observed range check, 462 the fit count and 550 the validation count. Table~\ref{tab:reuse} uses the remaining 7,465 cases. We threshold the fitted conditional means. Neither query calls $f$.

\begin{table}[htbp]
\centering\small
\caption{Descriptive estimates from the fitted law. The comparison is joint versus isolated. The final column bounds the number of switches under the stated smoothness condition.}\label{tab:reuse}
\medskip
\begin{tabular}{@{}lrrrr@{}}
\toprule
Income increase & Mean absolute change & Switches & Switch rate & Bounds\\
\midrule
$5\%$ & 0.0161 & 138 & 1.85\% & $[105,158]$\\
$10\%$ & 0.0303 & 232 & 3.11\% & $[204,245]$\\
\bottomrule
\end{tabular}
\end{table}

\paragraph{What can be bounded?}
For this synthetic function we can independently justify $H=4$ and $\beta=1$ in \eqref{eq:holder}. Each partial derivative of \eqref{eq:toy} in $(u,v)$ is at most $8/4=2$, so the gradient has $\ell_1$ norm at most four. The intervals in \eqref{eq:envelope} use that bound and the stored neighbors. At $(0.5,0.5)$ the interval is $[0.4936,0.5278]$. The estimated score exceeds $0.5$, but the decision remains unresolved under the bound. An opaque predictor may lack a defensible constant. In that case withhold this guarantee.

The first four columns use only the stored fit and the scenario definitions. For each profile the income increase $h$ gives $\Delta u=h x_1/60$. The isolated profile keeps $v$ fixed and the joint one adds $\widehat\rho\,\Delta u$ to $v$. For $x_2>0$ the relative change in experience is
\[
 \frac{\Delta x_2}{x_2}=\widehat\rho\,\frac{40}{60}\,\frac{x_1}{x_2}\,h.
\]
Only a specific ratio of starting values makes both relative changes equal. The last column also uses the external smoothness bound. More draws from the fitted law reduce numerical integration error. They add no evidence about the accuracy of the fitted law in the real population.

\newpage
\subsection{Do the same cases switch?}\label{sec:audit}
We now use a separate sample of 10,000 profiles from the synthetic reference law. This exercise checks agreement on the same inputs. It does not conflate score approximation with a difference in the distribution of starting profiles. With the fit and domain checks unchanged, 7,464 cases pass at all five endpoints. None of the 37,320 input vectors is an exact match to a fitted row.

First estimate the scores from the stored representation. Then, only for this audit, evaluate the original function at the same endpoints. The mean absolute score errors range from $0.0095$ to $0.0102$ across the five endpoints. Such averages give little information about which particular cases switch decisions at the threshold.

\begin{table}[htbp]
\centering\small
\caption{Switches between isolated and joint scenarios on 7,464 common audit cases. A missed switch occurs only under direct scoring. A spurious switch occurs only under the approximation.}\label{tab:audit}
\medskip
\begin{tabular}{@{}lrrrrrr@{}}
\toprule
Increase & Fitted & Direct & Missed & Spurious & Disagreement & Upper bound\\
\midrule
$5\%$ & 107 & 125 & 93 & 75 & $2.25\%$ & $3.83\%$\\
$10\%$ & 215 & 228 & 116 & 103 & $2.93\%$ & $4.51\%$\\
\bottomrule
\end{tabular}
\end{table}

At ten percent the two counts differ by 13, or 0.17 percentage points. The indicators disagree for $116+103=219$ cases. Only $228-116=112$ of the direct switches are also identified by the fitted mean. This distinction matters for a user seeking to identify affected cases. A close match in totals does not suffice.

\paragraph{Two different checks.}
The last column uses \eqref{eq:audit} with $J=2$ and $\eta=0.05$ for this illustrative fixed design. We round these upper limits upward. The calculation bounds disagreement of the \emph{point estimates} under the eligible audit law. Separately, applying \eqref{eq:envelope} to the same cases gives switch counts between 106 and 150 at five percent and between 202 and 249 at ten percent. These latter bounds concern the actual decisions on the given cases. They need no direct endpoint calls once $H$ is supplied. They do not require the cell mean to lie within the intersection.

\paragraph{A conservative test without new scores.}
For the $10\%$ income scenario, take the illustrative tolerance $\tau=0.02$. Among the 7,464 eligible cases, 202 pairs certainly switch, 47 remain unresolved and the other 7,215 certainly agree under the bound $H=4$. Using only the archive, the bound and the independent starting inputs, \eqref{eq:certtest} gives
\[
 p_{\rm bound}=\Pr\{\mathrm{Binomial}(7464,0.02)\ge202\}
             \simeq 1.95\times10^{-5}.
\]
The lower count alone would reject the $2\%$ null at a one-sided $5\%$ level for this single comparison. We chose this illustration after examining the results, so it is exploratory. A confirmatory design must fix the threshold, tolerance and comparisons in advance. The test uses neither the fitted count of 215 nor the direct count of 228. The 7,465 fitted-law draws of Table~\ref{tab:reuse} would answer a different population question.

\paragraph{Reproducibility.}
We fit on 20,000 scores and validate on 10,000 others. The query and bounded test run without the scoring function. Only the independent check uses 37,320 further evaluations. This demonstration provides no empirical evidence about a credit model.

\paragraph{Scope of the next comparison.}
The remaining calculations use direct access to $f$ and the known synthetic input law. They illustrate the statistical tests for a single step and a different eligibility rule. Their population, error allocation and conclusions are separate from the reuse experiment.

\newpage
\subsection{Direct scoring with a known input copula}
For a ten percent increase we check three profiles per record. The conditional percentile of experience is
\[
 H(v\mid u)=\frac{\partial C_0(u,v)}{\partial u}
            =[1+u^2(v^{-2}-1)]^{-3/2}.
\]
Require $0<u,v<1$ and $0.01\le H(v\mid u)\le0.99$ for all three profiles. This central range defines the population for the exercise and excludes some feasible tail profiles. The conditional percentile serves as an eligibility criterion and can change along the arrow. Simulating $U$ and an independent uniform $P$, then setting $V=[1+(P^{-2/3}-1)/U^2]^{-1/2}$, gives the required Clayton pairs. Of 10,000 evaluation profiles, 1,670 violate the input bounds and a further 322 fail the percentile rule. This leaves 8,008 profiles for all three comparisons. The results describe these eligible profiles under the specified synthetic law.

\subsection{What does the joint change add under direct scoring?}
For the three pairs ($K=3$), use $\alpha_F=\alpha_M=0.02$ and $\alpha_T=\alpha_S=0.005$. Set illustrative tolerances of $\varepsilon=0.03$ score units and $\tau=0.02$ of cases switching. These values illustrate how to read a report. A confirmatory study must set them before observing the scores. Equations~\eqref{eq:r} and \eqref{eq:hoeff} give $r_F=0.03997$ and $h=0.01887$. The monotone score makes signed and absolute means equal here.

\begin{table}[htbp]
\centering\small
\caption{Paired changes on the same 8,008 synthetic profiles. The last columns count crossings of $0.5$. The intervals cover the three mean absolute changes simultaneously with probability at least $0.98$ under the design.}\label{tab:demo}
\medskip
\begin{tabular}{@{}lrrrrr@{}}
\toprule
Comparison & $\widehat d_k$ & $\widehat M_k$ & $[L_k,U_k]$ & Up & Down\\
\midrule
Isolated vs.\ baseline & 0.0723 & 0.0516 & $[0.0327,0.0705]$ & 410 & 0\\
Joint vs.\ baseline    & 0.1145 & 0.0836 & $[0.0648,0.1025]$ & 659 & 0\\
Joint vs.\ isolated    & 0.0488 & 0.0320 & $[0.0132,0.0509]$ & 249 & 0\\
\bottomrule
\end{tabular}
\end{table}

All three gaps exceed $r_F$. The joint scenario places 249 more profiles above $0.5$ than the isolated scenario. Every switch is upward. The conditional two-sided probability under equal rates is $2^{-248}$. The observed switching rate is $249/8{,}008=3.11\%$. Under a rate of $2\%$, the upper binomial tail in \eqref{eq:binom} is $3.05\times10^{-11}$. Both values fall below $0.005/3$.

The switching rate clears the illustrative $2\%$ criterion. Does the average additional movement also exceed $0.03$ score units? The interval $[0.0132,0.0509]$ leaves this question open. A report that retained just one of these results would lose the distinction between the frequency of decision changes and the size of score movements.

\paragraph{Sensitivity to eligibility.}
An exploratory check retains the domain constraints and varies only the percentile filter. Without that filter the additional crossing rate is $256/8{,}330=3.07\%$. Restricting all three profiles to conditional percentiles between 5 and 95 gives $223/7{,}048=3.16\%$. The rates are similar in this simulation, but the populations differ. These descriptive comparisons fall outside the three planned tests.

\paragraph{Reproduction.}
Run \texttt{python Copula\_XAI\_10.py --no-plots} with Python 3.10 or later. The function \texttt{direct\_report()} uses design seed 1729 and evaluation seed 2026. The script saves the three planned comparisons and exploratory checks in \texttt{example\_report.json} in the \texttt{Copula\_XAI\_Ergebnisse} directory.

\newpage
\subsection{Where does the distribution change most?}
\begin{figure}[htbp]
\centering
\includegraphics[width=.90\linewidth]{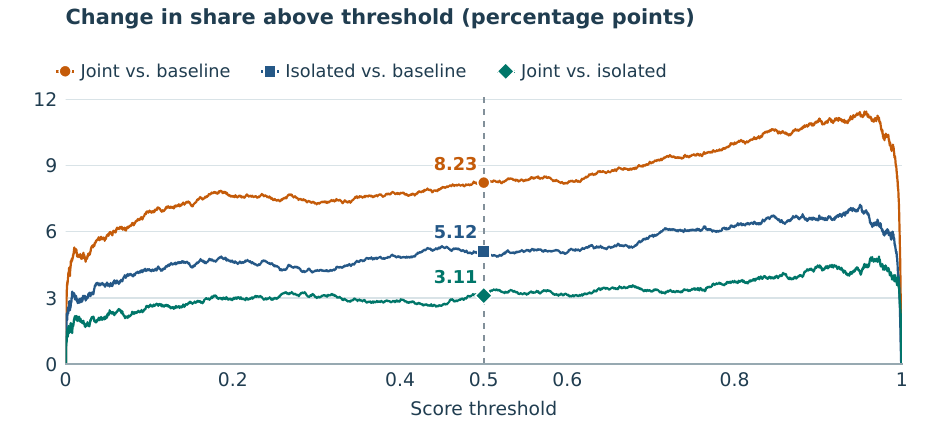}
\caption{The vertical line marks the decision threshold. At each threshold the orange curve equals the sum of the blue and green curves. Their maxima occur at different thresholds.}
\label{fig:gap}
\end{figure}

Figure~\ref{fig:gap} plots $-\widehat H_k(t)$, the change in the share above $t$. The joint change raises this share by 8.23 percentage points at $0.5$ and by up to 11.45 points near $0.955$. We inspect the curve with the uniform band and test crossings only at the fixed threshold $0.5$.

\subsection{How much depends on the movement rule?}\label{sec:alternative}
Keep the 8,008 eligible cases, the model and the income increment $d$ fixed. For an exploratory comparison replace the projection by a second joint endpoint $J^\star$. Preserve the conditional rank of experience as income moves from $u$ to $u+d$. Inverting $H(v^\star\mid u+d)=H(v\mid u)$ gives
\[
 v^\star=\left[1+\left(\frac{u}{u+d}\right)^2(v^{-2}-1)\right]^{-1/2}.
\]
All retained cases remain eligible. This finite step along a Rosenblatt path serves as a descriptive check on the movement rule. It estimates no derivative.

\begin{table}[htbp]
\centering\small
\caption{Decisions under projection ($J$) and conditional-rank preservation ($J^\star$).}\label{tab:path}
\medskip
\begin{tabular}{@{}lrrr@{}}
\toprule
& $W_{J^\star}\le 0.5$ & $W_{J^\star}>0.5$ & Total\\
\midrule
$W_J\le 0.5$ & 3,825 & 64 & 3,889\\
$W_J>0.5$ & 22 & 4,097 & 4,119\\
\midrule
Total & 3,847 & 4,161 & 8,008\\
\bottomrule
\end{tabular}
\end{table}

Relative to the isolated change, $J$ gives 249 additional positive decisions and $J^\star$ gives 291. Switching from $J$ to $J^\star$ increases the total by 42. Yet 86 profiles change sides, 64 upward and 22 downward. These differences show where the explanation depends on the movement rule.

\clearpage
\section{Discussion}\label{sec:discussion}

\subsection{What does the copula contribute?}\label{sec:contribution}
How much of the explanation depends on the orange arrow in Fig.~\ref{fig:clayton}? Replacing the linear projection with conditional-rank preservation changes 86 of 8,008 decisions. There are 64 upward and 22 downward crossings, a net increase of just 42 positive decisions (Table~\ref{tab:path}). Together with the margins, the input copula describes how often combinations occur. Both paths are compatible with the same reference law. The analyst must justify which path answers the question.

Type~I changes the target alone. Type~II allows specified companion movements. Type~III checks joint support under a dependence model. Applying the same filter to all endpoints keeps the cases comparable. Across filters, the switch rate ranges from $3.07\%$ to $3.16\%$ in Section~\ref{sec:example}. These similar rates describe different eligible populations.

A single fitted input--score law can supply scores for many supported scenarios. The cost of this flexibility is approximation error. With the path fixed, the estimated and actual switch counts differ by only 13 in the $10\%$ income scenario, yet the two procedures disagree on 219 of 7,464 cases (Table~\ref{tab:audit}). The test in Section~\ref{sec:cert} can establish that a population rate exceeds a tolerance under valid score bounds. Identifying the affected cases requires checking missed and spurious switches separately.

\subsection{Which changes matter in practice?}
For a model with several outputs, specify which combinations trigger an action. Count cases entering and leaving that region separately. The following examples are proposed study designs. The income simulation provides no evidence of performance in these domains.

\paragraph{Diagnostic decision support.}
A multi-label imaging model can return several finding scores for one examination \cite{Irvin2019}. Suppose a review rule flags an examination when two scores exceed their respective thresholds. Replay each image under two plausible acquisition-noise conditions. Even if the review workload stays constant, the paired comparison can identify examinations added to or removed from the review list. Assessing diagnostic accuracy would require independent reference labels.

\paragraph{Portfolio optimization.}
At a rebalance, raise one volatility estimate in isolation and then jointly with related market signals. Keep the forecasting rule, objective and constraints fixed \cite{Boyd2024}. For fully invested long-only portfolios the signed weight changes sum to zero. The quantity $\tfrac12\sum_r |w_{Jr}-w_{Ir}|$ measures the fraction of capital that would have to move between the two target allocations. A second question is whether the joint change makes a sector cap binding.

\paragraph{Risk management.}
For a fixed portfolio, compare an interest-rate shock with the same shock accompanied by wider credit spreads \cite{BCBS2018}. Suppose two desks breach their respective limits in $25\%$ and $50\%$ of cases under either scenario. The frequency of simultaneous breaches could still fall from $22.5\%$ to $2.5\%$.
Figure~\ref{fig:checker} in Appendix~\ref{sec:vector} illustrates this calculation.
Estimating this frequency requires a specified population of stresses. Excluding the tails could remove the very cases of interest.

\paragraph{Feature extraction.}
Vary one sensor reading and then allow correlated channels to move with it. A frozen encoder \cite{Vincent2010} may move an observation far in feature space while the downstream classifier keeps the same label. Reporting both changes locates the sensitivity within the pipeline. Removing a channel requires the separate validation in Section~\ref{sec:exclusion}.

\subsection{Where does the system under study begin and end?}
Under A7, inputs and outputs can both be internal to a larger system. The model-agnostic comparison applies to a fixed processing step satisfying A1--A7. Interpolation also requires the local checks in R1--R4.

\paragraph{Hierarchical multi-agent systems.}
A coordinator may aggregate reports from several agents and pass its recommendation to a supervisor \cite{WangMoA2025}. For the same procurement request, raise the estimated delivery delay, first alone and then with a related cost revision. Count requests that meet both criteria only after the cost revision. The supplier's order share falls below a specified level and the coordinator escalates the case. Each agent supplies one input block. The procurement request is the unit of analysis. Removing an agent can also change routing and would answer a different question.

\paragraph{Language models.}
Inputs, configuration and fitted parameters can vary together. Consider two wordings of the same request, two temperatures and two checkpoints. In a constructed two-token example, both checkpoints assign probability $0.90$ to the same token under the revised prompt at temperature $0.5$. Yet lowering the temperature from $1$ to $0.5$ increases the effect of the prompt revision from 25 to 40 percentage points at one checkpoint and from 50 to 80 at the other. The interaction is twice as large at the second checkpoint, 30 versus 15 percentage points. Each setting requires its own scores or a validated representation covering it. The eight probabilities describe one task. A global comparison repeats the design over a declared population of tasks.
Table~\ref{tab:llm06} in Appendix~\ref{sec:vector} gives all eight probabilities.

\subsection{Choosing the scope and cost of an explanation}
Reweighting observed records \cite{Bachoc2023} preserves valid profiles when the question concerns population composition. Cascade sensitivity \cite{Pesenti2021} measures the local response of a risk functional to a dependent stress. Hu and Mahadevan \cite{Hu2019} can estimate a first-order Sobol' index from a bivariate fit. Retaining all inputs merits the extra estimation effort when repeated finite changes may depend on interactions lost through marginalization (Section~\ref{sec:reduced}). Direct evaluations remain preferable when readily available.

The XAI question determines the cost. Comparing two complete language-model settings takes two scores per task. Estimating the three-way interaction above takes eight. With reusable logits, four forward passes suffice for those eight probabilities. Once the scenarios, eligibility criteria and error budget are fixed, the comparisons can be automated.

Sparse regions call for targeted data collection or abstention. Extrapolation requires independent justification. With many inputs, future experiments should compare adaptive neighborhoods and structured vine copulas \cite{Aas2009} at comparable coverage, tracking missed switches near the decision boundary. Autoregressive systems and feedback loops between agents require a sequential model of how outputs become future inputs.

\section{Conclusion}
Even all proper input--score laws and Sobol' indices can leave a switch probability undetermined. A full input--score law and a specified pairing retain the information needed on supported profiles. Valid score bounds permit a conservative test of the original rule. The practical limits are local coverage, estimation error and the availability of defensible bounds.

\clearpage
\appendix
\section{Extensions to vector outputs and other AI systems}\label{sec:vector}
A portfolio rule returns a vector of weights. A diagnostic classifier can return several finding scores for the same examination. In both cases an analyst may care about which outputs move together. Gamboa et al.\ extend variance-based sensitivity indices to vector responses \cite{Gamboa2013}. Here the comparison concerns a finite change of the input vector for the same cases.

For direct scoring retain the timing and fixed-model conditions of A7 and allow a deterministic vector response $\mathbf W_s=f(T_s(X))\in\mathcal W\subseteq\mathbb R^p$. Choose $\mathcal W$ to reflect constraints such as weights summing to one. For a measurable decision region $A\subseteq\mathcal W$, equation~\eqref{eq:push} gives
\begin{equation}\label{eq:jointprob}
 p_s(A)=\Pr(\mathbf W_s\in A\mid X\in E)
 =\frac{\displaystyle\int\mathbf 1\{Q(u)\in E\}\,
            \mathbf 1\{f(T_s(Q(u)))\in A\}\,dC_0(u)}
        {\displaystyle\int\mathbf 1\{Q(u)\in E\}\,dC_0(u)} .
\end{equation}
All integrals run over the reference rank space. Varying $A$ over lower orthants recovers the joint distribution. When the conditional output margins $G_{sr}$ are continuous, Sklar's theorem gives the unique output copula $C_s^W$ in
\[
 G_s(\mathbf t)=C_s^W\{G_{s1}(t_1),\ldots,G_{sp}(t_p)\}.
\]
The input copula $C_0$ describes which cases occur. The output copula describes dependence among the scores within one scenario. The pairing in A4 specifies how a case moves between scenarios. These are three distinct objects. If the population margins have atoms, the data law generally leaves the copula undetermined on parts of the cube. Even with continuous margins a constraint can make the joint law singular. The event calculation in \eqref{eq:jointprob} still applies.

\paragraph{A paired test for a joint decision.}
Choose $A$ before observing evaluation scores. For pair $k=(a,b)$ let $I_s=\mathbf 1\{\mathbf W_s\in A\}$. Count entries $N_+$ with $(I_a,I_b)=(0,1)$ and exits $N_-$ with $(I_a,I_b)=(1,0)$. Report both
\begin{equation}\label{eq:regionchange}
 \widehat\Delta_{k,A}=\frac{N_+-N_-}{n},
 \qquad
 \widehat s_{k,A}=\frac{N_++N_-}{n}.
\end{equation}
The first estimates $p_b(A)-p_a(A)$. The second estimates the fraction of cases that switch status in either direction. Under $H_0:p_b(A)=p_a(A)$, entry and exit probabilities are equal. Conditional on $N_++N_-$ the exact test of Section~\ref{sec:infer} applies, with one independent pair per case.

With $K$ pairs and $L_A$ declared regions per pair, use $\alpha_T/(K L_A)$ per directional test. Apply \eqref{eq:binom} at $\alpha_S/(K L_A)$ to test total switching. For componentwise distribution bands, count all $Kp$ comparisons in \eqref{eq:r}. A rejection for any region gives evidence against equality of the joint laws. Failure to reject over a finite list leaves other regions unresolved. For amounts of movement, specify units and a distance before evaluation. If $d(\mathbf W_a,\mathbf W_b)$ lies in $[0,L]$, \eqref{eq:hoeff} applies to its mean with the corresponding count of planned comparisons.

\paragraph{Choosing a region when no decision threshold is available.}
On an independent design sample, consider regions $A_{\mathbf t}=\{\mathbf w:w_r\le t_r\text{ for every }r\}$. For each pair, choose a threshold vector with a large absolute empirical probability difference, then fix that region before evaluating fresh cases. Under equality of the joint laws, probabilities agree for every such region. Conditional on the design, the paired test therefore remains valid for the selected region. Include each selected region in the error allocation. In high dimensions a restricted grid may miss important changes. Reusing the evaluation cases to select the most favorable threshold would invalidate the test.

\newpage
\subsection{Identical marginal distributions can conceal a joint shift}\label{sec:checker}
Consider a fixed model with three inputs $(H,U,V)$. Let $H$ be uniform on $(0,1)$ and independent of $(U,V)$. Define $a(u)=1$ in the outer quarters of the unit interval and $a(u)=-1$ in the middle half. Set $b(v)=1$ for $v>1/2$ and $b(v)=-1$ otherwise. On the unit square take the copula density
\begin{equation}\label{eq:checker}
 c_\gamma(u,v)=1+\gamma a(u)b(v),\qquad -1<\gamma<1 .
\end{equation}
Both sign functions integrate to zero, so both margins are uniform. Symmetry gives $\int_0^1 u\,a(u)\,du=0$. Hence $\mathbb E[UV]=1/4$ and the Pearson correlation is zero for every $\gamma$. All members of this family have the same input correlation matrix, consistent with the limitations of linear correlation discussed by Embrechts et al.\ \cite{Embrechts2002}.

For eligible profiles $0<H<1/2$, increase $H$ by $1/2$ and hold $U,V$ fixed. The model uses $H$ to select a scoring rule,
\[
 f(h,u,v)=
 \begin{cases}
 (u,v), & h<1/2,\\
 (u,1-v), & h\ge 1/2 .
 \end{cases}
\]
The two output margins remain uniform and their correlation stays zero. Because $H$ is independent of the two remaining inputs, the linear projection in \eqref{eq:arrows} also assigns zero movement to both companions. Reflecting the second coordinate changes the output copula density from $c_\gamma$ to $c_{-\gamma}$. Consider the event $A=\{w_1>3/4,\ w_2>1/2\}$. Its area is $1/8$, and the density is constant there. Thus
\begin{equation}\label{eq:checkerprob}
 p_0(A)=\frac{1+\gamma}{8},\qquad p_s(A)=\frac{1-\gamma}{8},\qquad
 p_s(A)-p_0(A)=-\frac{\gamma}{4}.
\end{equation}

\begin{figure}[htbp]
\centering
\includegraphics[width=.94\linewidth]{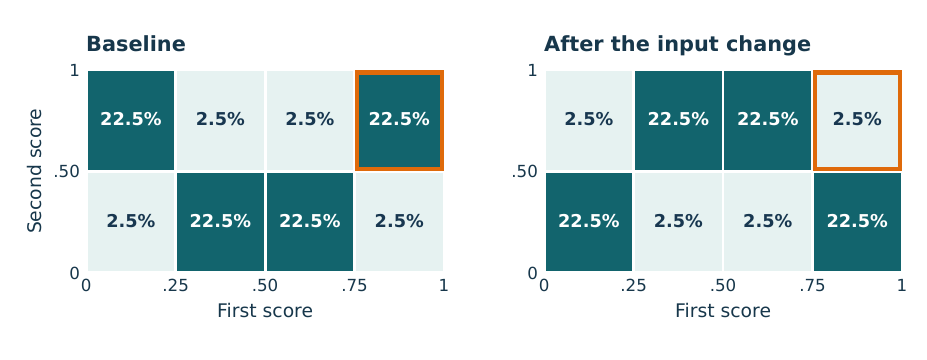}
\caption{Exact cell probabilities at $\gamma=0.8$. The outlined cell is the joint event $A$. Each column retains 25\% of cases and each row retains 50\%. The share meeting both criteria falls by 20 percentage points.}
\label{fig:checker}
\end{figure}

Only profiles with $U>3/4$ can switch, and every such profile switches except on a set of probability zero. Here 22.5\% of cases leave $A$ and 2.5\% enter. The total switching rate is 25\%. Under independence ($\gamma=0$), exactly as many cases switch, but net change is zero. The same correlation matrix and input step are compatible with either result. This construction establishes what correlations alone cannot identify. Direct paired data can also reveal the difference. The construction gives no ranking of fitted copula families on new data.

\newpage
\subsection{Applications and the choice of a decision region}\label{sec:applications}
The same change of a model output can matter for one decision and be immaterial for another. Each proposed application below specifies a unit of analysis, a feasible input change and an observable consequence. They are study designs. The synthetic calculation in Section~\ref{sec:example} supplies no evidence of performance in these domains.

\paragraph{Portfolio optimization.}
At a given rebalance, a forecasting model and a constrained optimizer map market inputs to a portfolio $w$. Dependence matters for asset allocation \cite{Patton2004}, while practical optimizers can incorporate costs and leverage constraints \cite{Boyd2024}. Consider a rise in a volatility signal, first alone and then with related signals. Recompute the weights under the same forecasting model, objective, constraints and deterministic rule for resolving ties. A full covariance input must remain positive semidefinite. Solving this fixed decision rule at each endpoint is consistent with A7. Retraining the forecasting model would be a different experiment.

For fully invested long-only weights, the signed changes sum to zero. A useful paired measure is $\frac12\sum_r|w_{br}-w_{ar}|\in[0,1]$, the share of the portfolio that must be reallocated between targets. A second question is how often a sector concentration cap becomes binding within a declared numerical tolerance. The cap itself cannot be exceeded by a feasible optimizer. Neither measure establishes a gain in future returns. Serial dependence across rebalance dates would require time-series inference in place of A6.

\paragraph{Risk management.}
Consider a stress test of a fixed portfolio, in the spirit of scenario-based risk analysis \cite{BCBS2018}. The inputs are interest-rate and credit-spread shocks. The outputs are projected losses on two desks at a common horizon. Estimate how often both losses exceed their respective limits on the same scenario. Separate breach rates can miss a change in concurrent exposure, as Figure~\ref{fig:checker} illustrates. If extreme but plausible events are the subject of study, define the tail population explicitly. The central percentile filter used for income would defeat that purpose. A curated list of stress cases supports case comparisons. Frequency claims require a stated probability law and a sampling design.

\paragraph{Diagnostic decision support.}
A multi-label image model can report several finding scores for one examination \cite{Irvin2019}. For the same source image, generate two inputs using prespecified acquisition-noise levels, keeping the full analysis pipeline fixed. A possible region consists of examinations in which both selected scores exceed predefined review thresholds. Report entries and exits by patient, using a single examination per independent patient for the simple paired test. The changed review rate measures workflow sensitivity. Assessing diagnostic accuracy requires independent reference labels. The noise model must reflect the acquisition process. A change to a raw pixel in isolation may produce an implausible image.

\paragraph{Feature extraction.}
A frozen encoder maps measurements into a vector of learned features \cite{Vincent2010}. Vary one calibrated sensor input and repeat the comparison with correlated channels. Measure movement in the representation on a fixed scale and check whether a fixed downstream classifier changes its decision. A large displacement with an unchanged label identifies representation sensitivity without a corresponding decision change. Removing a channel and training a smaller encoder requires the separate validation in Section~\ref{sec:exclusion}.

\newpage
\subsection{Agent contributions at a fixed aggregation stage}\label{sec:agents}
A layered system may pass responses from several agents to the next layer \cite{WangMoA2025}. Under A7 we can draw the boundary around one aggregation step. Its output may itself be an input to a higher-level agent. Let $c$ denote the task context and $B_j$ the recorded message or vector of signals supplied by agent $j$. For $m$ agents the frozen aggregation rule returns
\begin{equation}\label{eq:agents}
 \mathbf W=g(c,B_1,\ldots,B_m).
\end{equation}
One agent thus contributes one \emph{input block}, possibly with many coordinates. The messages may share evidence and be highly dependent. They are fixed before this aggregation step. The unit of observation is the task. Counting the messages of one task as independent replicates can understate uncertainty.

\paragraph{Example of a paired replay.}
Suppose specialist agents estimate supplier reliability, delivery delay and cost. The aggregator returns a vector of order shares and an escalation score. For the same procurement request, replace the delay estimate by a feasible higher value and keep the other reports fixed. Then allow the cost estimate to move by a prespecified projection estimated on separate, comparable tasks. Count requests that cross into the region where the supplier receives less than a declared share \emph{and} the escalation score exceeds its threshold. The contrast between the two replays measures how the accompanying cost revision changes the decision. It does not allocate causal credit to the delay agent.

Estimate dependence across reports within comparable task contexts. Shared evidence can produce correlation between two agents even if they never communicate. The correlation rule applies to meaningful numerical fields. Free text requires a specified alternative message with the same task context and a check for consistency with the other reports. Replacing a report, withholding it and removing the agent from the workflow answer different questions \cite{Lu2026Agents}. Removal may change routing, available tools and subsequent messages. A missing report is admissible only if the aggregator defines how to process it.

\subsection{Three levels of model-agnostic analysis}\label{sec:levels}
An explanation starts with a choice of what may vary. Write $W=f_{\theta,\lambda}(X)$, where $\lambda$ describes the configuration and $\theta$ the fitted parameters. The three levels in Table~\ref{tab:levels} can be used separately or in any feasible combination. They describe what the analyst changes. Types I--III in Section~\ref{sec:contribution} describe how to construct the input part of a scenario.

\begin{table}[htbp]
\centering\small
\caption{Three choices of variation for the same explanation task.}\label{tab:levels}
\medskip
\begin{tabular}{@{}p{.27\linewidth}p{.325\linewidth}p{.345\linewidth}@{}}
\toprule
Analysis level & What can vary & Example question \\
\midrule
I. Inputs $X$ & Measurements, features or task context & How does a longer delay affect order shares? \\[4pt]
II. Configuration $\lambda$ & Inference settings, training hyperparameters or architecture & How does temperature affect token probabilities? \\[4pt]
III. Fitted parameters $\theta$ & Learned coefficients, weight sets or saved checkpoints & Do two checkpoints score the same task differently? \\
\bottomrule
\end{tabular}
\end{table}

Level I requires only query access to the predictor. Levels II and III require access to the relevant alternatives. Hyperparameters can interact \cite{Hutter2014}. Changing the layer count can change the number of learned parameters \cite{Petty2024}. If a new architecture requires new weights, Levels II and III vary together. This comparison alone cannot isolate the effect of depth.

\newpage
\subsection{Combining levels in a language model}\label{sec:mixed}
Suppose an analyst asks whether fine-tuning changes how strongly a language model responds to a prompt revision at different decoding temperatures. For each task, define two prompts $x_0,x_1$ that preserve the intended question, two configurations $\lambda_0,\lambda_1$, and two compatible checkpoints $\theta_0,\theta_1$. With a common output scale, write
\begin{equation}\label{eq:mixedcells}
 W_{abc}=f_{\theta_c,\lambda_b}(x_a), \qquad a,b,c\in\{0,1\}.
\end{equation}
The paired difference $W_{111}-W_{000}$ measures the combined response. It leaves the contributions of the three changes unresolved. To ask whether the prompt effect depends on temperature at checkpoint $c$, compute
\begin{equation}\label{eq:int06}
 D_{bc}=W_{1bc}-W_{0bc},\qquad I_c=D_{1c}-D_{0c}.
\end{equation}
The difference $I_1-I_0$ measures how this interaction changes between checkpoints. All eight combinations must be meaningful for this comparison. With incompatible architectures, restrict the analysis to feasible pairs and report which effects remain unidentified.

\paragraph{An exact illustration.}
Consider two possible next tokens with known odds $o$ for the first token at temperature one. Scaling the logits by inverse temperature \cite{Ouyang2024} gives
\[
 W=\frac{o^{1/T}}{1+o^{1/T}},\qquad T_0=1,\quad T_1=0.5 .
\]
 For the original and revised prompts, choose odds $(1,3)$ at checkpoint 0 and $(1/3,3)$ at checkpoint 1. These values are constructed to show the calculation. They are independent of the credit simulation.

\begin{table}[htbp]
\centering\small
\caption{Probability of the first token under eight combinations. Each row compares two prompts on the same task.}\label{tab:llm06}
\medskip
\begin{tabular}{@{}ccrrr@{}}
\toprule
Checkpoint & Temperature & Original prompt & Revised prompt & Prompt effect \\
\midrule
0 & 1.0 & 0.50 & 0.75 & $+0.25$ \\
0 & 0.5 & 0.50 & 0.90 & $+0.40$ \\[2pt]
1 & 1.0 & 0.25 & 0.75 & $+0.50$ \\
1 & 0.5 & 0.10 & 0.90 & $+0.80$ \\
\bottomrule
\end{tabular}
\end{table}

The combined response is $0.90-0.50=0.40$. Both checkpoints assign probability $0.90$ to the first token under the revised prompt at $T=0.5$. Yet lowering the temperature increases the prompt effect by 15 percentage points at checkpoint 0 and by 30 at checkpoint 1. The difference of 15 percentage points across checkpoints would be invisible in the final probabilities alone. It is an interaction on the probability scale for this task.

\paragraph{What generalizes?}
The eight scores describe one task. For a global explanation, repeat the design across a declared task population. A copula can model how numerical descriptors such as prompt length and retrieval score occur together. The paired contrasts then average over this mix of tasks. Prompt wording and checkpoint identifiers are design choices. Their labels have no numerical correlation interpretation.

For inference on a prespecified interaction, compute $I_1-I_0$ once per independent task. With probabilities in $[0,1]$, this signed contrast lies in $[-4,4]$. Hoeffding's inequality \cite{Hoeffding1963} applies to its mean with range width eight and an error allocation for the planned tests. The eight scores on one task count as a single paired observation.

\newpage
\subsection{Choosing a design for the XAI objective}\label{sec:cost}
The cost of an explanation depends on the question, model access and required precision. A comparison of two complete systems can change all three levels at once using just two evaluations per case. Separating their interactions can require substantially more work. Three factors at two settings each yield eight combinations in a full factorial design \cite{NISTFactorial}.

\begin{table}[htbp]
\centering\small
\caption{Illustrative evaluation counts for 1,000 tasks. Each combination produces one score per task. The last column counts unbatched passes with reusable logits in Table~\ref{tab:llm06}.}\label{tab:cost06}
\medskip
\begin{tabular}{@{}p{.49\linewidth}rrr@{}}
\toprule
Explanation sought & Settings & Scores & Forward passes \\
\midrule
Prompt effect at one fixed setting & 2 & 2,000 & 2,000 \\
Combined change of all three levels & 2 & 2,000 & 2,000 \\
Prompt and temperature interaction & 4 & 4,000 & 2,000 \\
Interaction across checkpoints & 8 & 8,000 & 4,000 \\
\bottomrule
\end{tabular}
\end{table}

For a fixed prefix, raw logits can be reused at both temperatures. If an interface returns only the final score, each setting may need its own request. Sampling five full responses per task and setting in the last row would require 40,000 generations. Cost then also depends on sequence length and how responses are assessed. The repetitions remain nested within the same 1,000 tasks.

For planning, let $\mathcal R$ contain the distinct evaluations per case after reuse. In a common unit such as money or compute time, a first budget estimate is
\[
 C_{\rm total}=C_{\rm design}+C_{\rm fit}+n\sum_{d\in\mathcal R}r_d\,c_d+C_{\rm assessment}.
\]
Here $r_d$ counts repeated runs and $c_d$ is the expected cost of one run. Include input modeling and data preparation in the design term. Count any new training runs separately in $C_{\rm fit}$ and allow for human review in the last term. The practitioner should select the least costly feasible design that answers the stated XAI question at the required precision.

\subsection{Limits and extensions}\label{sec:limits}
The deterministic token probabilities in Table~\ref{tab:llm06} satisfy the timing condition in A7. Sampled texts require a stochastic extension with a defined outcome, replication protocol and treatment of within-task variation. Similarly, a replay explains one aggregation step. An extension to feedback between agents would track how messages update each agent's state and affect later decisions, including when the exchange stops. Powers of a correlation matrix cannot identify directed transmission.

With many inputs, singular value decomposition may guide exploration. A Marchenko--Pastur reference spectrum requires a suitable noise model \cite{MP1967}. Low variance alone cannot establish irrelevance. Future studies should compare input models on held-out joint events and validate feature removal on independent outcomes.

\clearpage
\section{Regional reweighting and refitting}\label{sec:regional}
Refitting under new population weights requires outcomes beyond the input--score archive. It addresses the sensitivity of the optimum to population composition.

\subsection{The objective in copula coordinates}
Let $\mathcal D=\{(x_i,y_i)\}_{i=1}^n$ with $x_i\in\mathbb R^m$. For a loss $\ell$ and parameter space $\Theta$, the empirical estimator solves \cite{Huber1981}
\begin{equation}
\hat{\theta} = \arg\min_{\theta \in \Theta} L(\theta; \mathcal{D}) = \arg\min_{\theta \in \Theta} \frac{1}{n} \sum_{i=1}^n \ell(x_i, y_i; \theta).
\end{equation}
The reference population objective is $L(\theta)=L_0(\theta)=\mathbb E[\ell(X,Y;\theta)]$. Writing $c$ for the density of $C_0$ when it exists and assuming marginal densities, Sklar's representation \cite{Sklar1959,Nelsen2006} gives
\begin{equation}
f_X(x) = c\big(F_1(x_1), \dots, F_m(x_m)\big) \prod_{j=1}^m f_j(x_j).
\end{equation}
Write $u_j=F_j(x_j)$ and let $F^{-1}$ act componentwise. Integrating over the conditional distribution of $Y$ given $X$ yields
\begin{equation}
L(\theta) = \int_{[0,1]^m} \tilde{\ell}(u; \theta)\, c(u)\, du,
\end{equation}
where $\tilde\ell(u;\theta)=\mathbb E[\ell(X,Y;\theta)\mid X=F^{-1}(u)]$. The copula determines the weights assigned to input configurations. The conditional response distribution and the model determine the loss at each configuration.

\subsection{Regional contributions to the objective}
One way to select a region for further investigation is to examine the integrand at the fitted parameter,
\begin{equation}
\Delta(u) = \tilde{\ell}(u; \hat{\theta}) \cdot c(u).
\end{equation}
Regional integrals give contributions to expected loss from frequency and severity. A large contribution need not change the fit. Adding a constant to the loss changes this map by a multiple of $c(u)$ while leaving the optimum fixed.

For a threshold $\tau$, define
\begin{equation}\label{eq:regions}
R_+(\tau) = \{u \in [0,1]^m : \Delta(u) \le \tau\}, \qquad R_-(\tau) = \{u \in [0,1]^m : \Delta(u) > \tau\}.
\end{equation}
Quantiles on a uniform grid select a share of volume. Observational quantiles select a share of the population. The resulting regions may differ.

\subsection{Trimming and sensitivity diagnostics}
For the illustrative trimming scenario, set $w_\tau(u)=\mathbf 1\{u\in R_+(\tau)\}$. If the retained region has positive probability, the reweighted density in the reference copula coordinates is
\begin{equation}\label{eq:trim}
q_\tau(u) = \frac{c(u)\, w_\tau(u)}{\int_{[0,1]^m} c(u)\, w_\tau(u)\, du}.
\end{equation}
The margins of $q_\tau$ can cease to be uniform. To isolate changes in dependence, vary the copula parameter while keeping the margins fixed.

\newpage
\subsection{Parameter stability under reweighting}
Let $q_s$ denote a prespecified scenario density in the reference coordinates. We hold the conditional distribution of $Y$ given $X$ fixed on the supported region. For a fitted conditional loss $\widehat{\tilde\ell}$, the scenario estimate is
\begin{equation}
\hat{\theta}_s = \arg\min_{\theta \in \Theta} \int_{[0,1]^m} \widehat{\tilde\ell}(u; \theta)\, q_s(u)\, du.
\end{equation}
Write $\theta(q)$ for the corresponding population minimizer using the true conditional loss. For comparable, identifiable parameters, the scenario hypothesis is
\begin{equation}
H_0: \theta(c) = \theta(q_s) \qquad \text{against} \qquad H_1: \theta(c) \neq \theta(q_s).
\end{equation}
For a fixed parameter scale a descriptive measure of the change is $\delta_\theta(s)=\|\hat\theta_s-\hat\theta\|$. A Wald statistic accounts for the covariance of the parameter difference,
\begin{equation}\label{eq:wald}
T_{\mathrm{param}}(q_s) = (\hat{\theta}_s - \hat{\theta})^\top \widehat{\Sigma}^{-1} (\hat{\theta}_s - \hat{\theta}),
\end{equation}
where $\widehat\Sigma$ estimates the covariance of the paired difference, including uncertainty from any fitted components. A $\chi^2_p$ reference distribution for $p=\dim(\theta)$ requires joint asymptotic normality, a nonsingular limiting covariance for the scaled difference and consistent covariance estimation \cite{Huber1981,White1982}. A threshold selected by searching the same data requires additional justification.

For comparison, the change in expected loss with the original fit held fixed is
\begin{equation}
\Delta L(q_s) = \int_{[0,1]^m} \tilde{\ell}(u; \hat{\theta})\, \big(q_s(u) - c(u)\big)\, du.
\end{equation}
This contrast differs from the change in the minimized objective, which compares $\inf_\theta L(\theta;q_s)$ with $\inf_\theta L(\theta;c)$, where $L(\theta;q)=\int\tilde\ell(u;\theta)q(u)\,du$. Only the latter allows the model to adapt to each population.

\subsection{Regional diagnostic}
The procedure below illustrates trimming in low dimensions. The threshold sweep is exploratory. A confirmatory test uses a scenario fixed independently of the evaluation sample.

\begin{center}
\begin{minipage}{.97\linewidth}
\small\hrule\smallskip
\textbf{Special case}\quad Regional reweighting in copula coordinates\par\smallskip\hrule
\begin{enumerate}\setlength{\itemsep}{1pt}
\item Fit the reference model, marginal distributions and copula.
\item Evaluate $\widehat\Delta(u_k)$ on an interior grid in $(0,1)^m$ using the estimated conditional loss.
\item For each selected quantile level, compute the grid threshold $\tau$.
\item[]\quad Identify $R_+(\tau)$ and $R_-(\tau)$ using \eqref{eq:regions}.
\item[]\quad If retained mass is positive, form $q_\tau$ using \eqref{eq:trim}.
\item[]\quad Refit under $q_\tau$ and record $\delta_\theta(\tau)=\|\hat\theta_\tau-\hat\theta\|$ when identifiable.
\item Report the contribution map, retained mass and sensitivity profile.
\item For a prespecified scenario, evaluate \eqref{eq:wald} if its inferential conditions hold.
\end{enumerate}
\hrule
\end{minipage}
\end{center}

\clearpage

\let\originalbibliography\thebibliography
\renewcommand{\thebibliography}[1]{\originalbibliography{#1}\setlength{\itemsep}{2.8pt}}


\begin{thebibliography}{10}

\bibitem{Patton2004}
A.~J. Patton.
\newblock On the out-of-sample importance of skewness and asymmetric dependence
  for asset allocation.
\newblock {\em Journal of Financial Econometrics}, 2:130--168, 2004.

\bibitem{Sklar1959}
Abe Sklar.
\newblock Fonctions de r{\'e}partition {\`a} $n$ dimensions et leurs marges.
\newblock {\em Publications de l'Institut de Statistique de l'Universit{\'e} de
  Paris}, 8:229--231, 1959.

\bibitem{Nelsen2006}
Roger~B. Nelsen.
\newblock {\em An Introduction to Copulas}.
\newblock Springer, 2nd edition, 2006.

\bibitem{Bachoc2023}
Fran{\c{c}}ois Bachoc, Fabrice Gamboa, Max Halford, Jean-Michel Loubes, and
  Laurent Risser.
\newblock Explaining machine learning models using entropic variable
  projection.
\newblock {\em Information and Inference: A Journal of the IMA},
  12(3):1686--1715, 2023.

\bibitem{Pesenti2021}
S.~M. Pesenti, P.~Millossovich, and A.~Tsanakas.
\newblock Cascade sensitivity measures.
\newblock {\em Risk Analysis}, 41(12):2392--2414, 2021.

\bibitem{Pesenti2025}
Silvana~M. Pesenti, Pietro Millossovich, and Andreas Tsanakas.
\newblock Differential quantile-based sensitivity in discontinuous models.
\newblock {\em European Journal of Operational Research}, 322(2):554--572,
  2025.

\bibitem{Hu2019}
Z.~Hu and S.~Mahadevan.
\newblock Probability models for data-driven global sensitivity analysis.
\newblock {\em Reliability Engineering \& System Safety}, 187:40--57, 2019.

\bibitem{Gamboa2016}
Fabrice Gamboa, Alexandre Janon, Thierry Klein, Agn{\`e}s Lagnoux, and
  Cl{\'e}mentine Prieur.
\newblock Statistical inference for {Sobol} pick-freeze {Monte Carlo} method.
\newblock {\em Statistics}, 50(4):881--902, 2016.

\bibitem{Bastani2017}
Osbert Bastani, Carolyn Kim, and Hamsa Bastani.
\newblock Interpreting blackbox models via model extraction.
\newblock arXiv:1705.08504, 2017.

\bibitem{Scharer2026}
Kai Sch{\"a}rer and Wolfgang Trutschnig.
\newblock Estimating conditional distributions via {Sklar's} theorem and
  empirical checkerboard approximations, with consequences to nonparametric
  regression.
\newblock arXiv:2602.01144, 2026.

\bibitem{Ribeiro2016}
Marco~Tulio Ribeiro, Sameer Singh, and Carlos Guestrin.
\newblock ``{Why Should I Trust You?}'' explaining the predictions of any
  classifier.
\newblock In {\em Proceedings of the 22nd ACM SIGKDD International Conference
  on Knowledge Discovery and Data Mining}, 2016.

\bibitem{Lundberg2017}
Scott~M. Lundberg and Su-In Lee.
\newblock A unified approach to interpreting model predictions.
\newblock In {\em Advances in Neural Information Processing Systems (NeurIPS)},
  volume~30, 2017.

\bibitem{Aas2021}
K.~Aas, M.~Jullum, and A.~L{\o}land.
\newblock Explaining individual predictions when features are dependent: More
  accurate approximations to {Shapley} values.
\newblock {\em Artificial Intelligence}, 298:103502, 2021.

\bibitem{Jullum2021}
M.~Jullum, A.~Redelmeier, and K.~Aas.
\newblock {groupShapley}: Efficient prediction explanation with {Shapley}
  values for feature groups.
\newblock arXiv:2106.12228, 2021.

\bibitem{Black2020}
Emily Black, Samuel Yeom, and Matt Fredrikson.
\newblock {FlipTest}: Fairness testing via optimal transport.
\newblock In {\em Proceedings of the 2020 Conference on Fairness,
  Accountability, and Transparency}, pages 111--121. ACM, 2020.

\bibitem{IlIdrissi2024}
Marouane Il~Idrissi, Nicolas Bousquet, Fabrice Gamboa, Bertrand Iooss, and
  Jean-Michel Loubes.
\newblock Quantile-constrained {Wasserstein} projections for robust
  interpretability of numerical and machine learning models.
\newblock {\em Electronic Journal of Statistics}, 18(2):2721--2770, 2024.

\bibitem{Panagiotelis2012}
Anastasios Panagiotelis, Claudia Czado, and Harry Joe.
\newblock Pair copula constructions for multivariate discrete data.
\newblock {\em Journal of the American Statistical Association},
  107(499):1063--1072, 2012.

\bibitem{Feldman2024}
Joseph Feldman and Daniel~R. Kowal.
\newblock Nonparametric copula models for multivariate, mixed, and missing
  data.
\newblock {\em Journal of Machine Learning Research}, 25(164):1--50, 2024.

\bibitem{Rosenblatt1952}
Murray Rosenblatt.
\newblock Remarks on a multivariate transformation.
\newblock {\em The Annals of Mathematical Statistics}, 23(3):470--472, 1952.

\bibitem{Sugiyama2007}
Masashi Sugiyama, Matthias Krauledat, and Klaus-Robert M{\"u}ller.
\newblock Covariate shift adaptation by importance weighted cross validation.
\newblock {\em Journal of Machine Learning Research}, 8:985--1005, 2007.

\bibitem{Hoeffding1963}
Wassily Hoeffding.
\newblock Probability inequalities for sums of bounded random variables.
\newblock {\em Journal of the American Statistical Association},
  58(301):13--30, 1963.

\bibitem{Dai2022}
B.~Dai, X.~Shen, and W.~Pan.
\newblock Significance tests of feature relevance for a black-box learner.
\newblock {\em IEEE Transactions on Neural Networks and Learning Systems},
  2022.
\newblock Early access.

\bibitem{Aich2025}
A.~Aich, M.~M. Murshed, S.~Hewage, and A.~Mayeaux.
\newblock A copula based supervised filter for feature selection in diabetes
  risk prediction using machine learning.
\newblock arXiv:2505.22554, 2025.
\newblock Revised March 2026.

\bibitem{Yan2025}
X.~Yan, S.~Shang, D.~Li, and Y.~Dang.
\newblock An efficient and interactive feature selection approach based on
  copula entropy for high-dimensional genetic data.
\newblock {\em Scientific Reports}, 15:30100, 2025.

\bibitem{Lakens2017}
Dani{\"e}l Lakens.
\newblock Equivalence tests: A practical primer for $t$ tests, correlations,
  and meta-analyses.
\newblock {\em Social Psychological and Personality Science}, 8(4):355--362,
  2017.

\bibitem{Williamson2023}
Brian~D. Williamson, Peter~B. Gilbert, Noah~R. Simon, and Marco Carone.
\newblock A general framework for inference on algorithm-agnostic variable
  importance.
\newblock {\em Journal of the American Statistical Association},
  118(543):1645--1658, 2023.

\bibitem{Aas2009}
Kjersti Aas, Claudia Czado, Arnoldo Frigessi, and Henrik Bakken.
\newblock Pair-copula constructions of multiple dependence.
\newblock {\em Insurance: Mathematics and Economics}, 44(2):182--198, 2009.

\bibitem{Nagler2016}
Thomas Nagler and Claudia Czado.
\newblock Evading the curse of dimensionality in
  nonparametric density estimation with simplified
  vine copulas.
\newblock {\em Journal of Multivariate Analysis},
  151:69--89, 2016.

\bibitem{Torre2019}
Emiliano Torre, Stefano Marelli, Paul Embrechts, and Bruno Sudret.
\newblock A general framework for data-driven uncertainty quantification under
  complex input dependencies using vine copulas.
\newblock {\em Probabilistic Engineering Mechanics}, 55:1--16, 2019.

\bibitem{Wang2025}
Wei~Siang Wang, Christine Amsler, and Peter Schmidt.
\newblock A randomly swapped bootstrap for paired data: testing equality of
  distribution for correlated samples.
\newblock {\em Empirical Economics}, 69:2609--2626, 2025.

\bibitem{Massart1990}
Pascal Massart.
\newblock The tight constant in the {Dvoretzky--Kiefer--Wolfowitz} inequality.
\newblock {\em The Annals of Probability}, 18(3):1269--1283, 1990.

\bibitem{Fagerland2013}
Morten~W. Fagerland, Stian Lydersen, and Petter Laake.
\newblock The {McNemar} test for binary matched-pairs data: mid-$p$ and
  asymptotic are better than exact conditional.
\newblock {\em BMC Medical Research Methodology}, 13:91, 2013.

\bibitem{Clayton1978}
D.~G. Clayton.
\newblock A model for association in bivariate life tables and its application
  in epidemiological studies of familial tendency in chronic disease incidence.
\newblock {\em Biometrika}, 65:141--151, 1978.

\bibitem{Irvin2019}
Jeremy Irvin, Pranav Rajpurkar, Michael Ko, Yifan Yu, Silviana Ciurea-Ilcus,
  Chris Chute, Henrik Marklund, Behzad Haghgoo, Robyn Ball, Katie Shpanskaya,
  Jayne Seekins, David~A. Mong, Safwan~S. Halabi, Jesse~K. Sandberg, Ricky
  Jones, David~B. Larson, Curtis~P. Langlotz, Bhavik~N. Patel, Matthew~P.
  Lungren, and Andrew~Y. Ng.
\newblock {CheXpert}: A large chest radiograph dataset with uncertainty labels
  and expert comparison.
\newblock In {\em Proceedings of the AAAI Conference on Artificial
  Intelligence}, volume~33, pages 590--597, 2019.

\bibitem{Boyd2024}
Stephen Boyd, Kasper Johansson, Ronald Kahn, Philipp Schiele, and Thomas
  Schmelzer.
\newblock {Markowitz} portfolio construction at seventy.
\newblock {\em The Journal of Portfolio Management}, 50(8):117--160, 2024.

\bibitem{BCBS2018}
{Basel Committee on Banking Supervision}.
\newblock Stress testing principles.
\newblock Guidelines, Bank for International Settlements, October 2018.

\bibitem{Vincent2010}
Pascal Vincent, Hugo Larochelle, Isabelle Lajoie, Yoshua Bengio, and
  Pierre-Antoine Manzagol.
\newblock Stacked denoising autoencoders: Learning useful representations in a
  deep network with a local denoising criterion.
\newblock {\em Journal of Machine Learning Research}, 11:3371--3408, 2010.

\bibitem{WangMoA2025}
Junlin Wang, Jue Wang, Ben Athiwaratkun, Ce~Zhang, and James Zou.
\newblock {Mixture-of-Agents} enhances large language model capabilities.
\newblock In {\em International Conference on Learning Representations}, 2025.

\bibitem{Gamboa2013}
Fabrice Gamboa, Alexandre Janon, Thierry Klein, and Agn{\`e}s Lagnoux.
\newblock Sensitivity indices for multivariate outputs.
\newblock {\em Comptes Rendus Math{\'e}matique}, 351(7--8):307--310, 2013.

\bibitem{Embrechts2002}
Paul Embrechts, Alexander~J. McNeil, and Daniel Straumann.
\newblock Correlation and dependence in risk management: Properties and
  pitfalls.
\newblock In {\em Risk Management: Value at Risk and Beyond}, pages 176--223.
  Cambridge University Press, 2002.

\bibitem{Lu2026Agents}
Mingyu Lu, Yushan Huang, Chris Lin, and Su-In Lee.
\newblock Agents that matter: How subtle choices shape agent attribution in
  multi-agent systems.
\newblock arXiv:2605.27621v2, 2026.

\bibitem{Hutter2014}
Frank Hutter, Holger Hoos, and Kevin Leyton-Brown.
\newblock An efficient approach for assessing hyperparameter importance.
\newblock In {\em Proceedings of the 31st International Conference on Machine
  Learning}, volume 32(1) of {\em Proceedings of Machine Learning Research},
  pages 754--762, 2014.

\bibitem{Petty2024}
Jackson Petty, Sjoerd van Steenkiste, Ishita Dasgupta, Fei Sha, Dan Garrette,
  and Tal Linzen.
\newblock The impact of depth on compositional generalization in transformer
  language models.
\newblock In {\em Proceedings of the 2024 Conference of the North American
  Chapter of the Association for Computational Linguistics: Human Language
  Technologies}, volume~1, pages 7239--7252. Association for Computational
  Linguistics, 2024.

\bibitem{Ouyang2024}
Siru Ouyang, Shuohang Wang, Minhao Jiang, Ming Zhong, Donghan Yu, Jiawei Han,
  and Yelong Shen.
\newblock Temperature-centric investigation of speculative decoding with
  knowledge distillation.
\newblock In {\em Findings of the Association for Computational Linguistics:
  {EMNLP} 2024}, pages 13125--13137. Association for Computational Linguistics,
  2024.

\bibitem{NISTFactorial}
{National Institute of Standards and Technology}.
\newblock Two-level full factorial designs.
\newblock In {NIST/SEMATECH} e-Handbook of Statistical Methods, Section
  5.3.3.3.1.

\bibitem{MP1967}
V.~A. Marchenko and L.~A. Pastur.
\newblock Distribution of eigenvalues for some sets of random matrices.
\newblock {\em Mathematics of the USSR-Sbornik}, 1(4):457--483, 1967.

\bibitem{Huber1981}
Peter~J. Huber.
\newblock {\em Robust Statistics}.
\newblock Wiley, 1981.

\bibitem{White1982}
Halbert White.
\newblock Maximum likelihood estimation of misspecified models.
\newblock {\em Econometrica}, 50(1):1--25, 1982.



\end{thebibliography}
\end{document}